\PassOptionsToPackage{table}{xcolor}
\RequirePackage{fix-cm}
\documentclass[10pt,twocolumn,letterpaper]{article}
\usepackage[T1]{fontenc}
\usepackage[pagenumbers]{cvpr}
\newlength{\CVPRAboveCaptionSkip}
\newlength{\CVPRBelowCaptionSkip}

\newcommand{\todo}[1]{{\color{red}#1}}

\usepackage{booktabs}
\usepackage{multirow}

\usepackage[table]{xcolor}
\definecolor{groupgray}{RGB}{240, 240, 240}
\definecolor{bestgreen}{RGB}{226,242,235}

\usepackage{graphicx}
\usepackage{svg}

\definecolor{worst}{HTML}{E9BFC1}
\definecolor{poor}{HTML}{F4D9CA}
\definecolor{mid}{HTML}{FAF4D8}
\definecolor{good}{HTML}{E2EFD8}
\definecolor{best}{HTML}{BAD8CA}

\usepackage{tabularx}
\definecolor{cvprblue}{rgb}{0.21,0.49,0.74}

\definecolor{deltaPlus}{HTML}{6FA77B}
\definecolor{deltaMinus}{HTML}{D88888}

\usepackage{xcolor}
\usepackage{enumitem}
\usepackage{xspace}
\usepackage{booktabs}
\usepackage{colortbl}
\usepackage{multirow}
\usepackage{makecell}
\usepackage{lipsum} 
\usepackage{textcomp} 
\usepackage{gensymb} 
\usepackage{wrapfig} 

\usepackage[labelsep=period]{caption}
\renewcommand{\paragraph}[1]{\vspace{0.2em}\noindent \textbf{#1}}

\providecommand{\todo}[1]{}
\renewcommand{\todo}[1]{\textcolor{MyDarkRed}{{[TODO: #1]}}}

\definecolor{MyDarkRed}{rgb}{0.66, 0.16, 0.16}
\definecolor{MyDarkBlue}{rgb}{0.16, 0.16, 0.66}

\newcommand{\PaperTitle}{ScanRepair: Benchmarking Agentic Recovery of Missing Surfaces\\ in LiDAR Scans}

\newcommand{\bench}{ScanRepair\xspace}

\usepackage{placeins,ragged2e}
\usepackage{longtable,needspace}
\usepackage{tcolorbox}
\tcbuselibrary{breakable,listings,skins}
\tcbset{promptbox/.style={enhanced,listing only,
 colback=black!3,colframe=black!50,colbacktitle=black!11,coltitle=black,
 boxrule=.6pt,arc=0pt,outer arc=0pt,borderline={.6pt}{0pt}{black!50},left=5pt,right=5pt,top=4pt,bottom=4pt,
 fonttitle=\normalfont\small, before skip=6pt,after skip=7pt,
 listing options={basicstyle=\ttfamily\fontsize{8}{9.6}\selectfont,
 breaklines=true,breakatwhitespace=true,columns=fullflexible,keepspaces=true,
 showstringspaces=false,tabsize=2}}}

\ifdefined\ScanRepairRedline
  \DeclareRobustCommand{\rev}[1]{{\color{red!75!black}#1}}

\else
  \DeclareRobustCommand{\rev}[1]{{\color{black}#1}}

\fi

\ifdefined\ScanRepairRedline
  
\else
  
\fi

\usepackage[pagebackref,breaklinks,colorlinks,allcolors=cvprblue]{hyperref}
\def\confName{CVPR}
\def\confYear{2027}
\title{\PaperTitle}
\author{Jiaxing Chen\textsuperscript{1,3}\quad Guanying Chen\textsuperscript{2*}\quad Zhiyong Xu\textsuperscript{2}\quad Yijing Chen\textsuperscript{2}\quad Lingteng Qiu\textsuperscript{3}\\Yuqi Zhang\textsuperscript{3}\quad Chuan Huang\textsuperscript{4,1}\quad Shuguang Cui\textsuperscript{3,1}\\[9pt]
{\fontsize{11}{13}\selectfont\textsuperscript{1}\,FNii-Shenzhen\qquad
\textsuperscript{2}\,Sun Yat-sen University\qquad
\textsuperscript{3}\,CUHKSZ\qquad
\textsuperscript{4}\,SIAS, UESTC}}

\makeatletter
\@ifundefined{nolinenumbers}{\newenvironment{nolinenumbers}{}{}}{}
\makeatother

\hypersetup{pdfauthor={Jiaxing Chen, Guanying Chen, Zhiyong Xu, Yijing Chen, Lingteng Qiu, Yuqi Zhang, Chuan Huang, Shuguang Cui},pdftitle={ScanRepair: Benchmarking Agentic Recovery of Missing Surfaces in LiDAR Scans}}

\makeatletter
\patchcmd{\@maketitle}{\vskip .375in}{\vskip .195in}{}{\PackageError{scanrepair}{Title top spacing patch failed}{}}
\patchcmd{\@maketitle}{\vspace*{24pt}}{\vspace*{15pt}}{}{\PackageError{scanrepair}{Title-author spacing patch failed}{}}
\patchcmd{\@maketitle}{\vskip .5em}{\vskip 0pt}{}{\PackageError{scanrepair}{Author bottom spacing patch failed}{}}
\patchcmd{\@maketitle}{\vspace*{12pt}}{\vspace*{2pt}}{}{\PackageError{scanrepair}{Title bottom spacing patch failed}{}}
\makeatother

\AddToHookNext{shipout/foreground}{%
  \put(\dimexpr1in+\oddsidemargin\relax,\dimexpr74pt-\paperheight\relax){%
    \makebox(0,0)[lb]{\rule{.4\columnwidth}{.4pt}}%
  }%
  \put(\dimexpr1in+\oddsidemargin\relax,\dimexpr62pt-\paperheight\relax){%
    \makebox(0,0)[lb]{\normalfont\fontsize{8}{9}\selectfont
      \textsuperscript{*}Corresponding author}%
  }%
}

\begin{document}
\twocolumn[{
    \renewcommand{\twocolumn}[1][]{#1}
    \maketitle
    \begin{minipage}{\textwidth}
    \centering
    \captionsetup{hypcap=false}
      \centering
  \includegraphics[width=\textwidth]{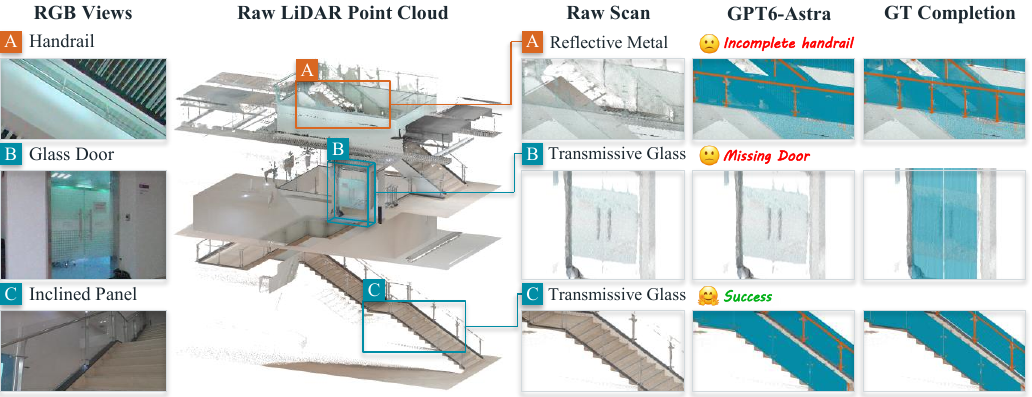}%
  \captionof{figure}{Reconstructing transmissive glass surfaces and reflective metal structures from real scans.
  The stairwell overview highlights three regions: a handrail (A), a glass door (B), and an inclined glass panel (C).
  Close-up views compare the raw scan, \emph{GPT6-Astra} with our proposed toolkit, and ground-truth completion.
  Cyan and orange denote glass surfaces and metal structures, respectively.}
  \label{fig:teaser}

    \end{minipage}
    \vspace{\textfloatsep}
}]
\begin{abstract}
LiDAR-based digitization of buildings and indoor spaces often leaves glass
and reflective metal structures missing or distorted. Recovering these
surfaces requires identifying their physical presence, metric location, and
finite boundaries by combining evidence across views. Existing methods
predict missing geometry from images or partial point clouds, or recover it
through geometric pipelines tailored to specific structures. Coding agents
offer a flexible way to combine visual evidence and geometric computation by
inspecting observations, choosing reconstruction strategies for different
structures, executing code, and revising results using visual feedback. To evaluate
how reliably these agents recover missing surfaces from real scans, we introduce
\bench{}, a benchmark comprising eight complex real-world scenes,
with calibrated multi-view RGB, colored LiDAR, and annotated surface instances.
We also provide geometric tools for measurement, reconstruction, and
verification. Experiments across 18 agent configurations and conventional
reconstruction baselines show the promise of agentic surface recovery, while
tool benefits vary across models. However, agents still miss surfaces and
recover inaccurate boundaries, motivating agent frameworks with better
observation planning and result verification.~{\normalfont\href{https://chjx395.github.io/ScanRepair/}{Project~page: https://chjx395.github.io/ScanRepair/.}}
\end{abstract}

\section{Introduction}\label{sec:intro}

LiDAR scanning captures 3D scene geometry for mapping and digital twins,
but glass and reflective metal structures, such as windows, glass doors,
barriers, and handrails, often produce missing or displaced returns
\cite{glassguard,glassrecon}. A scan may capture background behind
a glass pane but miss the pane. Recovering these surfaces
requires determining their physical presence, metric location, and
finite boundaries.

Images provide complementary evidence: pane boundaries, frame intersections,
and the same edge viewed from different camera centers constrain geometry
that LiDAR fails to measure. GlassRecon and SILICA infer glass-aware depth using image-based priors
\cite{glassrecon,silica}. Scene-completion models such as Seen2Scene infer
missing geometry from partial scans \cite{seen2scene}. These approaches do
not explicitly choose and reconcile physical correspondences across the
available camera views. This matters when a reflected edge resembles a real
boundary, or when nearby panes require distinct depths and extents.

Geometric pipelines demonstrate that combining visual and LiDAR evidence can
recover architectural glass. GlassGuard, for example, constructs and verifies
plane hypotheses through specialized association and consistency rules
\cite{glassguard}. Such pipelines require substantial engineering and encode
assumptions about the target structures. Tilted panes, small door windows,
and connected reflective rails may require different observations and
reconstruction strategies. Coding agents offer a different route. They
can examine images, select measurements, write and execute reconstruction
code, and reconsider a hypothesis using rendered feedback
\cite{viga,literealityagent}. The agent determines which evidence and geometric
operations each structure needs. How reliably agents can make these decisions
and recover missing surfaces from real scans remains an open question.

To evaluate this capability, we introduce \bench{} (Fig.~\ref{fig:teaser}),
a benchmark comprising eight real-world scenes spanning indoor environments
and building frontages. It combines registered colored LiDAR, calibrated
multi-view RGB, and instance-level annotations of glass and reflective metal
surfaces. Repeated frames, occlusions, and thin connected structures challenge
surface discovery and boundary recovery. Annotation combines temporary opaque
patches on accessible glass with agent--human correction for complex or
hard-to-reach structures.

We establish an evaluation protocol with common scene inputs and
category-specific surface outputs, measuring geometric accuracy and coverage.
Moreover, we provide a geometry toolkit for measurement, reconstruction, and
verification to study how tool access affects reconstruction performance
across agent frameworks.
Our experiments show the promise and current limits of agentic surface
recovery. The strongest evaluated agent outperforms the evaluated glass-depth
and scene-completion baselines in indoor and outdoor scenes. Reconstruction
quality and computational cost vary across agent configurations, while tool
benefits depend on the model and surface category. Persistent omissions and
boundary errors motivate agent frameworks with better observation planning
and result verification. 

Our contributions are:
\begin{itemize}[leftmargin=*,labelindent=0pt,itemsep=1pt,topsep=2pt]
  \item We introduce \bench{}, a benchmark for recovering missing glass and
  reflective metal surfaces in real-world LiDAR scans, providing calibrated multi-view RGB, colored LiDAR, and instance-level surface
  annotations.
  \item We establish an evaluation protocol for agentic surface recovery,
  with common inputs and outputs, geometric accuracy and coverage
  metrics, and an optional geometry toolkit for measurement, reconstruction,
  and verification.
  \item We evaluate diverse agent configurations and conventional baselines,
  revealing differences in reconstruction quality, tool benefits, and
  computational cost, as well as persistent limitations in coverage and
  boundary recovery.
\end{itemize}

\begin{figure*}[t]
  \centering
  \includegraphics[width=\textwidth]{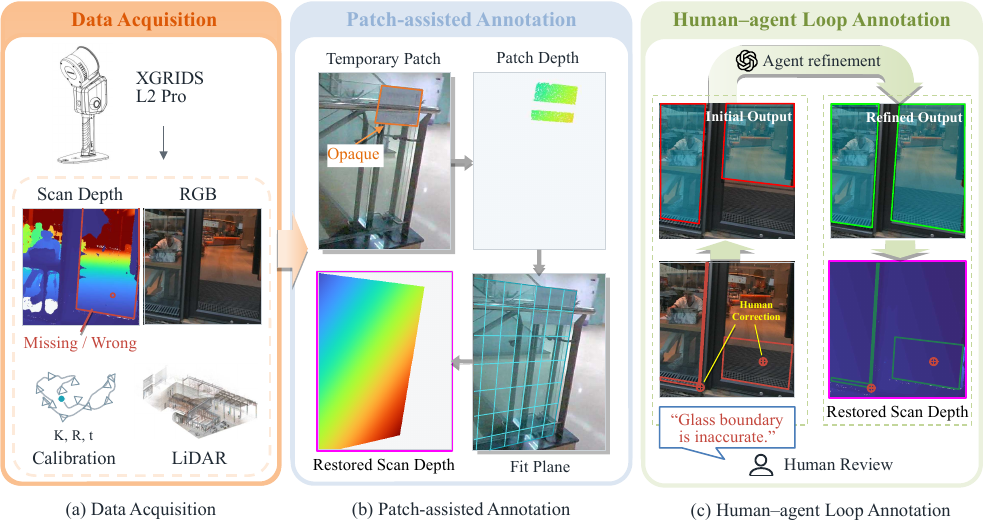}%
  \caption{Benchmark acquisition and annotation.
  (a) RGB, LiDAR, and calibration: $\mathrm{K}$ denotes camera intrinsics, and
  $\mathrm{R}$ and $\mathrm{t}$ denote camera extrinsic.
  Scan depth is missing or inaccurate on glass.
  (b) Temporary opaque patches provide measured depth. Plane fitting extends
  this support to complete the glass surface.
  (c) Human feedback corrects agent proposals to obtain refined geometry and depth.}
  \label{fig:benchmark}
\end{figure*}

\begin{figure*}[t]
  \centering
  \includegraphics[width=\textwidth]{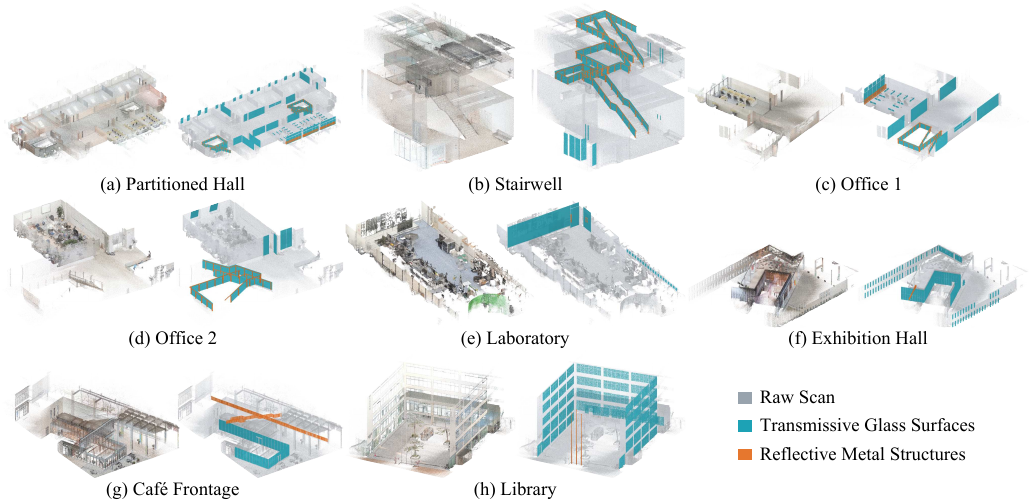}%
  \caption{Eight real-world scenes in the benchmark.
  Each scene pairs the original RGB-colored point cloud with its ground-truth annotations.
  The scenes cover a partitioned hall, a stairwell, two offices, a laboratory,
  an exhibition hall, a caf\'{e} frontage, and a library.}
  \label{fig:dataset}
\end{figure*}

\section{Related Work}\label{sec:related}

\paragraph{Benchmarks for transparent and reflective perception.}
Existing benchmarks differ in target scale and available observations~\cite{segmenting,3dref,3dreflecnet,seeingandseeing}.
TransCG~\cite{transcg} and ClearPose~\cite{clearpose} emphasize transparent household objects, providing
RGB-D supervision for depth completion, manipulation, or object pose.
Booster~\cite{booster} moves toward difficult scene surfaces but
centers on stereo pairs and dense disparity supervision.
GlassRecon~\cite{glassrecon} and SILICA's Mirage 18k~\cite{silica} address architectural glass through RGB-D
or image-depth annotations. \bench{} instead starts
from registered building-scale surveys, where many calibrated views and a common
LiDAR map accompany 3D surface instances. It jointly includes glass panes
and reflective rails in cluttered indoor and building-frontage scenes.

\paragraph{Benchmarks for agentic 3D tasks.}
LEGO-Bench~\cite{legobench} studies executable reconstruction, and Code4Scene~\cite{code4scene} studies scene construction and editing.
4DCodeBench~\cite{codebench4d} studies dynamic inverse graphics, and Frontier3DBench~\cite{frontier3d} spans object, scene, and interactive-world creation. \bench{} complements these tasks with real acquisition
defects, existing metric observations, and annotated surface instances.

\paragraph{Reconstruction with learned priors.}
One family predicts geometry from image or shape priors~\cite{cleargrasp,mirror3d,learndepthestimation,rgbdlocalimplict,consistentdepthprediction}.
GlassRecon~\cite{glassrecon} aligns foundation-model depth with reliable sensor observations, while SILICA~\cite{silica} jointly estimates glass segmentation and depth using diffusion priors. These methods address corrupted depth in images.
A complementary family completes partial 3D geometry~\cite{pcn,grnet,snowflakenet,sgnn,anchorcomplete}. PoinTr~\cite{pointr} and AdaPoinTr~\cite{adapointr} operate on point sets, and Seen2Scene~\cite{seen2scene} and PatchScene~\cite{patchscene} learn scene-level completion with flow or diffusion models.
Such priors suggest plausible structure but cannot alone identify a pane's metric location and physical boundary.
Our task makes the calibrated visual evidence available for explicit measurement and verification.

\paragraph{Reconstruction with geometric constraints.}
Geometry-driven methods connect visual cues and range measurements~\cite{rpvmap,surffill}, optimize reflective planes across scans~\cite{detectionandutilization}, or estimate glass planes while suppressing virtual reflection returns~\cite{grass}.
GlassGuard~\cite{glassguard} associates image masks with LiDAR-supported structures, constructs bounded plane hypotheses, and verifies them before map integration.
Its near-vertical planar assumption illustrates the trade-off between a carefully designed pipeline and the variety of glass encountered in real surveys.
GLINT~\cite{glint} instead models reflected and transmitted radiance to reconstruct scene-scale transparency. These approaches show the value of physical constraints~\cite{neto,nerfren,nero}. Agentic repair adapts its operations to each target, including curved reflective structures.

\paragraph{Agents for reconstruction.}
Language agents interleave reasoning and actions~\cite{react} or generate executable programs~\cite{vipergpt,codeaspolicies}.
VIGA~\cite{viga} interleaves executable graphics programs with image inspection, LiteReality-Agent~\cite{literealityagent} iteratively edits programs using specialized tools, and SceneAgent~\cite{sceneagent} coordinates reconstruction and correction for simulation. The AHa-3D~\cite{aha3d} software project also targets indoor reconstruction.
We build on this common planning--solving--review workflow.

\begin{figure*}[t]
  \centering
  \includegraphics[width=\textwidth]{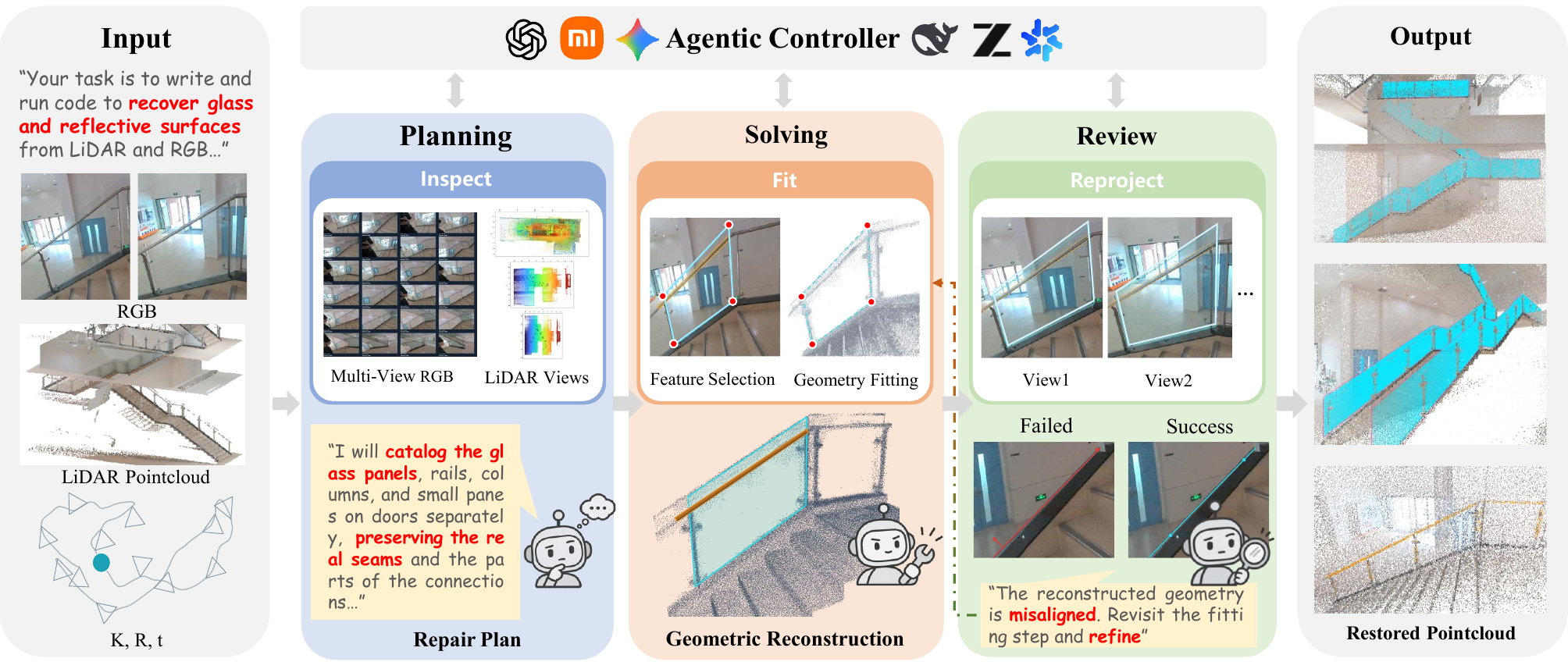}%
  \caption{Common agent workflow. Planning inspects the RGB, LiDAR, and calibration
  ($\mathrm{K},\mathrm{R},\mathrm{t}$), Solving stage fits geometry and samples finite
  surfaces, review stage reprojects and verifies the output. The controller revises
  earlier decisions using feedback.}
  \label{fig:protocol}
\end{figure*}

\section{ScanRepair Benchmark}\label{sec:benchmark}

\subsection{Task Definition}\label{sec:task}
\bench{} uses data acquired by mobile LiDAR scanning in real buildings and
adjacent outdoor spaces. The registered scans preserve realistic density
variation, occlusion, and material-dependent missing or displaced returns.
Each input comprises a colored point cloud
$\mathcal{P}=\{(\mathbf{x}_k,\mathbf{c}_k)\}$ and calibrated images
$\mathcal{I}=\{(I_i,\mathrm{K}_i,\mathrm{R}_i,\mathrm{t}_i)\}$.
Here $\mathrm{K}_i$ contains camera intrinsics, and
$\mathbf{x}_{\mathrm{cam}}=\mathrm{R}_i\mathbf{x}_{\mathrm{world}}+
\mathrm{t}_i$ defines the pose. The task targets glass surfaces and reflective
metal members that are missing or sparsely captured during LiDAR scanning,
and reconstructs their surface points:
\begin{equation}
 (\mathcal{P},\mathcal{I})\longrightarrow
 (\widehat G_{\mathrm{glass}},\widehat G_{\mathrm{metal}}).
 \label{eq:task}
\end{equation}
Both outputs use the filtered scan's world coordinates and meter units.
They contain reconstructed surface additions, with glass and metal exported
separately from the original scan. Agents choose the geometric representations
and programs used to reconstruct each surface.

\subsection{Target Surfaces and Scanning Failures}\label{sec:categories}
\emph{Transmissive glass surfaces} include panes, doors, partitions, and
barriers. Laser transmission can leave these surfaces unmeasured while
returning points from objects behind them. \emph{Reflective bar surfaces}
include metal handrails and related thin members. Specular reflection can
reduce or displace their returns. Small cross-sections further limit their
sampling. We refer to these two material categories as glass and metal.

\subsection{Dataset Construction and Annotation}\label{sec:dataset}
We select glass and reflective metal for their prevalence in buildings and
unreliable LiDAR returns. Eight XGRIDS L2Pro scenes cover interiors and
building frontages, providing calibrated images, colored LiDAR, and
category-specific references with 1,380 bounded glass instances
(Figs.~\ref{fig:benchmark} and~\ref{fig:dataset}).
More data and details are provided \mbox{in the supplementary material}.

Figure~\ref{fig:benchmark} illustrates two annotation routes selected by
accessibility and structural complexity. For accessible glass, temporary
opaque paper patches, following the principle used in SILICA~\cite{silica},
provide depth observations. We fit the supporting plane to these observations
and complete the glass surface within its boundary. For complex structures
or hard-to-reach targets, such as elevated glass, an agent reconstructs
geometry from calibrated images and LiDAR, and human feedback corrects
surface identity, position, and extent. The annotation loop is separate from
\mbox{autonomous agent evaluation}.

Both routes include manual annotation and refinement of instance identity
and finite boundaries. The annotated surfaces are sampled into category point clouds
with instance IDs. Projecting these 3D instances through the calibrated
cameras, with visibility handling, also yields instance masks in the RGB
views. The same annotated geometry therefore supports both 3D surface
comparison and image-space depth evaluation.

\section{Agent Workflow and Geometry Tools}\label{sec:protocol}

\subsection{Common Agent Workflow}\label{sec:workflow}
Figure~\ref{fig:protocol} organizes the common agent workflow into
\emph{Planning}, \emph{Solving}, and \emph{Review}, coordinated by an agentic
controller. The inputs are RGB images, LiDAR, camera parameters, and the task.
The output is reconstructed surface geometry. This organization reflects the
inspect--execute--revise behavior of existing coding agents
\cite{viga,literealityagent}.

During \emph{Planning}, the agent inspects scene views and scan regions,
identifies candidate panes or reflective members, and selects observations
and geometric models. During \emph{Solving}, it fits and reconstructs these
models by writing code or invoking tools, then samples their finite surfaces
into point clouds. Planes describe glass, while railings can require paths,
cross-sections, and connections assembled from tubes or rectangular members.
During \emph{Review}, it reprojects the reconstruction into source views,
compares boundaries and depth layers, and inspects the completed scan in 3D.
Detected discrepancies feed back to observation selection or fitting before
the agent exports the result.

We evaluate two modes with the same reconstruction task prompt and coding
environment. In \emph{Prompt} mode, the agent receives the task prompt alone.
In \emph{Tool} mode, it additionally receives our proposed toolkit and usage
documentation. The agent autonomously decides which operations to invoke or
adapt. This paired comparison isolates access to the toolkit. The full prompt
and tool interfaces are provided in the supplementary material.

\subsection{Tools for Reconstruction}\label{sec:tools}
Our toolkit combines inspection and calibration, point- and line-based
reconstruction, finite-surface sampling, LiDAR-supported fitting, and
projection and review utilities. Below we describe the reconstruction
operations. The complete interfaces are in the supplementary material.

\begin{figure}[t]
  \centering
  \captionsetup{skip=4pt}
  \includegraphics[width=\linewidth]{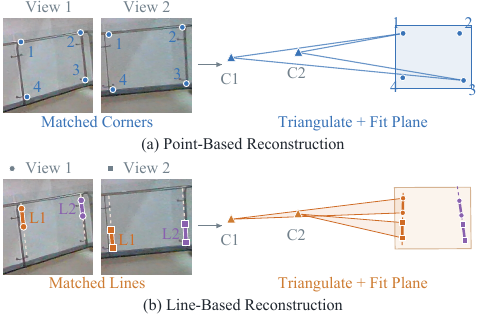}%
  \caption{Tool examples with manually selected observations: (a) matched corners and (b) matched physical edges. Endpoint correspondence is unnecessary in (b).}
  \label{fig:skill-point-line-tools}
\end{figure}

\paragraph{Points and lines.}
\texttt{triangulate} estimates a 3D corner from corresponding pixels in
multiple views and refines it using robust reprojection residuals. The agent
can fit a plane to reconstructed corners (Fig.~\ref{fig:skill-point-line-tools}(a)).
For an edge whose visible endpoints differ across views,
\texttt{triangulate-line} instead fits the common supporting line
(Fig.~\ref{fig:skill-point-line-tools}(b)). Back-projected rays from view $i$
span an interpretation plane with normal $\mathbf{m}_i$ through camera center
$\mathrm{C}_i=-\mathrm{R}_i^{\top}\mathrm{t}_i$. A line
$\mathbf{X}=\mathbf{a}+s\mathbf{d}$ must satisfy
\begin{equation}
 \mathbf{m}_i^{\top}\mathbf{d}=0,\qquad
 \mathbf{m}_i^{\top}(\mathbf{a}-\mathrm{C}_i)=0.
 \label{eq:line}
\end{equation}
The first condition constrains its direction. The second places it in the
observation plane. Multi-center consensus and robust refinement reject
inconsistent observations. \texttt{fit-plane-from-lines} then estimates a
plane $\mathbf{n}^{\top}\mathbf{X}=b$ from distinct compatible lines using
$\mathbf{n}^{\top}\mathbf{d}_j=0$ and
$\mathbf{n}^{\top}\mathbf{a}_j=b$. Nearly coincident observation planes give
weak depth constraints, so the tools report conditioning and reject
underdetermined fits.

\paragraph{Finite extent and sampling.}
A solved supporting plane still extends infinitely. \texttt{atlas} projects
source images onto plane coordinates so the agent can inspect the pane's
boundary, frame, and openings. The agent specifies an outer polygon and any
holes in this coordinate system, and \texttt{sample} then generates points only
on the bounded surface. Fitting establishes position and orientation;
boundary selection limits the reconstruction to the physical glass surface.

\paragraph{LiDAR support.}
\texttt{cloud-check} examines scan bounds, units, and alignment. Reliable
points selected through a local region or slice can constrain a plane via
\texttt{fit-plane}, complementing the image-based routes above. The agent
must distinguish the pane's support from frames and background returns.
The input scan provides spatial context for comparing original and repaired
geometry, and its depth helps identify occluded points when projecting a
reconstruction back into an image.

\begin{figure*}[t]
    \centering
    \includegraphics[width=\textwidth,trim=0 90bp 0 0,clip]{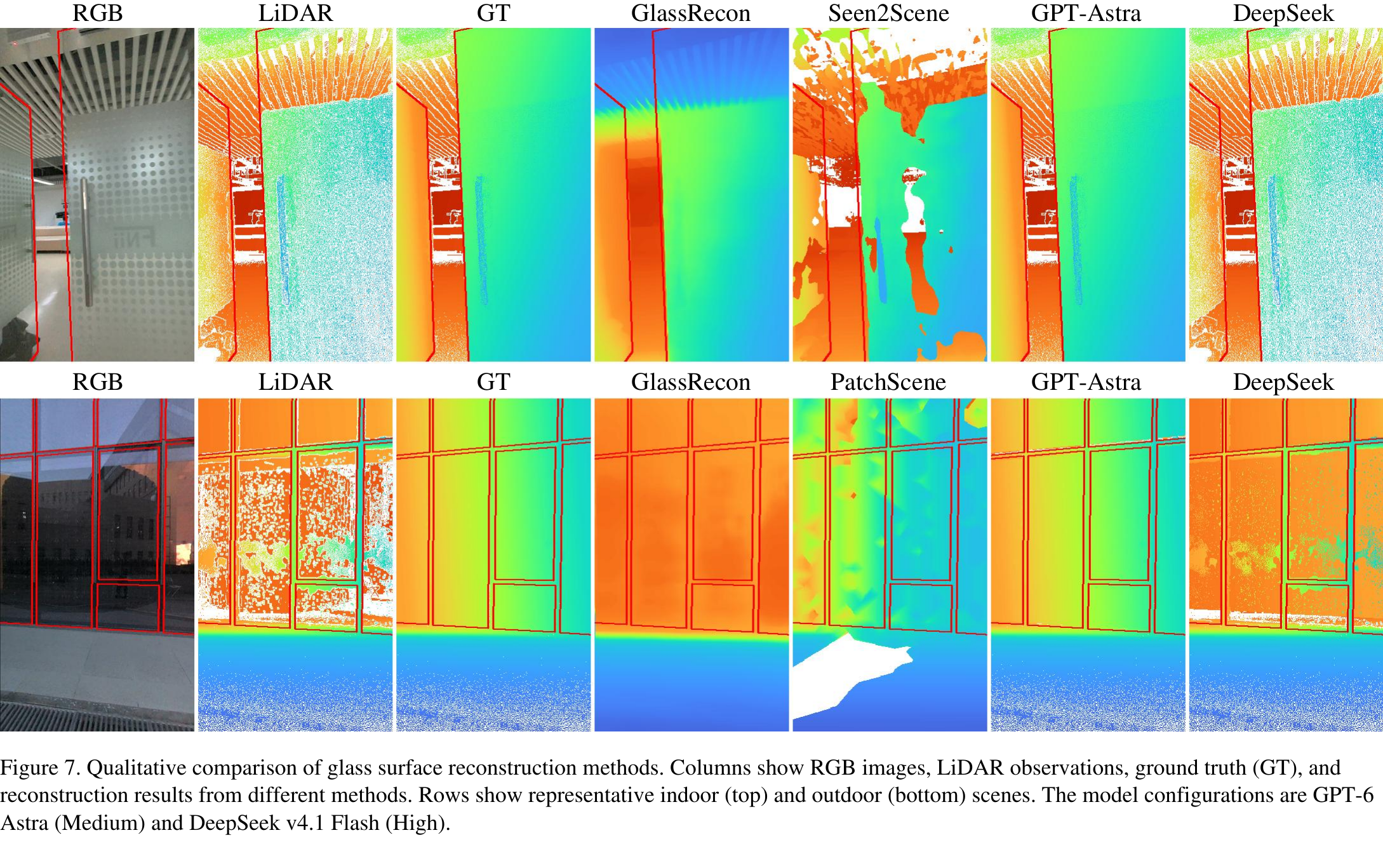}%
    \caption{Qualitative comparison of glass surface reconstruction methods. 
    Columns show RGB images, LiDAR observations, ground truth (GT), and reconstruction results from different methods. 
    Rows show representative indoor (top) and outdoor (bottom) scenes. 
    The model configurations are \emph{GPT-6 Astra} (Medium) and \emph{DeepSeek v4.1 Flash} (High).}
    \label{fig:baseline_comparison}
\end{figure*}

\section{Experiments}\label{sec:experiments}

\subsection{Experimental Setup}\label{sec:setup}

\paragraph{Non-agent baselines.}
We compare with GlassRecon~\cite{glassrecon} for glass-depth reconstruction,
Seen2Scene~\cite{seen2scene} for indoor scene completion, and
PatchScene~\cite{patchscene} for outdoor scene completion.
For GlassRecon, calibrated RGB keyframes are selected independently for each
virtual camera at translation, rotation, or time thresholds of 0.5\,m,
$20^\circ$, or 5\,s. DA3-Large predicts a depth prior from each full RGB view,
which is aligned to projected SLAM LiDAR depth using the official local
alignment procedure. LiDAR projection applies visibility filtering and
preserves the original pixel locations of retained measurements.
Seen2Scene completes LiDAR-derived TSDF volumes over overlapping blocks,
while PatchScene completes voxelized LiDAR occupancy through spatial expansion.
Both completion methods use pretrained weights without fine-tuning.

\paragraph{Agent baselines.}
We compare nine multimodal coding model settings on the same eight scenes.
\emph{MiMo v2.6 Pro} (Default), \emph{GLM 5.3 Flash} (High), \emph{Qwen 3.8 Flash} (Xhigh),
\emph{Gemini 3.8 Flash} (High), and \emph{DeepSeek v4.1 Flash} (High) run through OpenCode.
\emph{GPT-6 Sol} (Medium, Xhigh) and \emph{GPT-6 Astra} (Medium, Xhigh) run through Codex.
Each setting is evaluated in two modes: \emph{Prompt} supplies the task
prompt, while \emph{Tool} additionally supplies our toolkit.
Both modes receive the same RGB images, camera intrinsics and poses, filtered
LiDAR, and reconstruction task. Predictions are separate point clouds for
glass and reflective metal surfaces. Agents choose methods and libraries.
Further method implementation details are provided \mbox{in the supplementary material}.

\begin{table}[!t]
\centering
\fontsize{8}{9.5}\selectfont
\setlength{\tabcolsep}{2pt}
\renewcommand{\arraystretch}{1.1}

\caption{Depth reconstruction comparison on our benchmark.}

\label{tab:baseline_depth}

\resizebox{\columnwidth}{!}{%
\begin{tabular}{@{}l cc cc cc@{}}
\toprule
Method
& \multicolumn{2}{c}{Glass}
& \multicolumn{2}{c}{Bar}
& \multicolumn{2}{c}{Combined} \\
\cmidrule(lr){2-3}
\cmidrule(lr){4-5}
\cmidrule(lr){6-7}
& AbsRel$\downarrow$ & $\delta_1\uparrow$
& AbsRel$\downarrow$ & $\delta_1\uparrow$
& AbsRel$\downarrow$ & $\delta_1\uparrow$ \\
\midrule

\rowcolor{black!7}[0pt][0pt]
\multicolumn{7}{@{}c@{}}{\emph{I. Indoor Scenes}} \\
GlassRecon & \underline{0.6156} & 46.30 & - & - & \underline{0.6156} & 46.30 \\
Seen2Scene & 0.9871 & 30.12 & 0.8629 & 21.69 & 0.9814 & 30.45 \\
DeepSeek v4.1 Flash (High) & 1.3707 & \underline{61.62} & \underline{0.1091} & \underline{87.10} & 1.3294 & \underline{62.78} \\
GPT-6 Astra (Medium) & \textbf{0.3461} & \textbf{90.47} & \textbf{0.0570} & \textbf{92.76} & \textbf{0.3336} & \textbf{90.80} \\

\midrule
\rowcolor{black!7}[0pt][0pt]
\multicolumn{7}{@{}c@{}}{\emph{II. Outdoor Scenes}} \\
GlassRecon & \underline{0.1685} & 77.62 & - & - & \underline{0.1685} & 77.62 \\
PatchScene & 0.1696 & 80.26 & 0.3567 & 50.26 & 0.1748 & 79.64 \\
DeepSeek v4.1 Flash (High) & 0.5715 & \underline{80.42} & \underline{0.3270} & \underline{64.63} & 0.5145 & \underline{82.75} \\
GPT-6 Astra (Medium) & \textbf{0.0417} & \textbf{98.32} & \textbf{0.0805} & \textbf{90.54} & \textbf{0.0397} & \textbf{98.60} \\

\bottomrule
\end{tabular}%
}

\end{table}
\begin{table*}[t]
\centering
\caption{Evaluation of agentic methods on our benchmark at $\tau=2$\,cm. Precision, recall, and F1 are percentages. CD is in centimeters.
 Inline deltas in Block II are Tool minus Prompt, where green denotes an increase and red a decrease.}
\label{tab:main}
\providecommand{\metricdelta}[3]{\mbox{#1\hspace{1pt}{\fontsize{6}{7}\selectfont\textcolor{#2}{#3}}}}
\resizebox{\textwidth}{!}{%
\begin{tabular}{@{}lc*{4}{r}@{\hspace{5pt}}*{4}{r}@{}}
\toprule
Model (Reasoning) & Mode & \multicolumn{4}{c}{Transmissive Glass Surfaces} & \multicolumn{4}{c}{Reflective Bar Surfaces} \\
\cmidrule(lr){3-6}\cmidrule(lr){7-10}
 & & Precision$\uparrow$ & Recall$\uparrow$ & F1$\uparrow$ & CD$\downarrow$ & Precision$\uparrow$ & Recall$\uparrow$ & F1$\uparrow$ & CD$\downarrow$ \\
\midrule
\rowcolor{black!7}[0pt][0pt]\multicolumn{10}{@{}c@{}}{\emph{I. Best Observed Prompt Configurations}} \\
MiMo v2.6 Pro (Default) & Prompt & 11.21 & 4.05 & 5.95 & 215.03 & 10.95 & 8.26 & 9.42 & 492.70 \\
GLM 5.3 Flash (High) & Prompt & 11.14 & 4.15 & 6.04 & 262.70 & 14.63 & 5.57 & 8.07 & 1173.39 \\
Qwen 3.8 Flash (Xhigh) & Prompt & 12.40 & 8.50 & 10.09 & 183.35 & 1.96 & 0.81 & 1.14 & 608.82 \\
Gemini 3.8 Flash (High) & Prompt & 15.19 & 8.21 & 10.66 & \underline{182.76} & 8.53 & 7.07 & 7.73 & 658.61 \\
DeepSeek v4.1 Flash (High) & Prompt & \underline{16.36} & \underline{9.46} & \underline{11.99} & 210.12 & \underline{25.34} & \underline{20.17} & \underline{22.47} & \underline{417.56} \\
GPT-6 Astra (Xhigh) & Prompt & \textbf{62.71} & \textbf{56.49} & \textbf{59.44} & \textbf{17.64} & \textbf{61.65} & \textbf{65.40} & \textbf{63.47} & \textbf{144.69} \\
\midrule
\rowcolor{black!7}[0pt][0pt]\multicolumn{10}{@{}c@{}}{\emph{II. Tool Counterparts}} \\
MiMo v2.6 Pro (Default) & Tool & \metricdelta{\underline{23.82}}{deltaPlus}{+12.62} & \metricdelta{\underline{14.31}}{deltaPlus}{+10.26} & \metricdelta{\underline{17.88}}{deltaPlus}{+11.93} & \metricdelta{\underline{161.60}}{deltaMinus}{\textminus 53.43} & \metricdelta{1.15}{deltaMinus}{\textminus 9.80} & \metricdelta{0.82}{deltaMinus}{\textminus 7.44} & \metricdelta{0.95}{deltaMinus}{\textminus 8.46} & \metricdelta{845.26}{deltaPlus}{+352.57} \\
GLM 5.3 Flash (High) & Tool & \metricdelta{12.09}{deltaPlus}{+0.95} & \metricdelta{8.75}{deltaPlus}{+4.60} & \metricdelta{10.15}{deltaPlus}{+4.11} & \metricdelta{238.31}{deltaMinus}{\textminus 24.38} & \metricdelta{11.59}{deltaMinus}{\textminus 3.04} & \metricdelta{8.37}{deltaPlus}{+2.81} & \metricdelta{9.72}{deltaPlus}{+1.66} & \metricdelta{687.51}{deltaMinus}{\textminus 485.88} \\
Qwen 3.8 Flash (Xhigh) & Tool & \metricdelta{13.44}{deltaPlus}{+1.03} & \metricdelta{7.40}{deltaMinus}{\textminus 1.11} & \metricdelta{9.54}{deltaMinus}{\textminus 0.55} & \metricdelta{186.12}{deltaPlus}{+2.77} & \metricdelta{8.38}{deltaPlus}{+6.42} & \metricdelta{4.95}{deltaPlus}{+4.14} & \metricdelta{6.22}{deltaPlus}{+5.08} & \metricdelta{681.19}{deltaPlus}{+72.36} \\
Gemini 3.8 Flash (High) & Tool & \metricdelta{4.44}{deltaMinus}{\textminus 10.75} & \metricdelta{1.48}{deltaMinus}{\textminus 6.73} & \metricdelta{2.22}{deltaMinus}{\textminus 8.44} & \metricdelta{326.31}{deltaPlus}{+143.55} & \metricdelta{2.91}{deltaMinus}{\textminus 5.62} & \metricdelta{2.65}{deltaMinus}{\textminus 4.42} & \metricdelta{2.77}{deltaMinus}{\textminus 4.96} & \metricdelta{\underline{602.36}}{deltaMinus}{\textminus 56.25} \\
DeepSeek v4.1 Flash (High) & Tool & \metricdelta{12.54}{deltaMinus}{\textminus 3.82} & \metricdelta{9.70}{deltaPlus}{+0.24} & \metricdelta{10.94}{deltaMinus}{\textminus 1.05} & \metricdelta{163.65}{deltaMinus}{\textminus 46.47} & \metricdelta{\underline{13.17}}{deltaMinus}{\textminus 12.18} & \metricdelta{\underline{10.00}}{deltaMinus}{\textminus 10.18} & \metricdelta{\underline{11.37}}{deltaMinus}{\textminus 11.10} & \metricdelta{663.61}{deltaPlus}{+246.05} \\
GPT-6 Astra (Xhigh) & Tool & \metricdelta{\textbf{66.06}}{deltaPlus}{+3.36} & \metricdelta{\textbf{59.31}}{deltaPlus}{+2.82} & \metricdelta{\textbf{62.50}}{deltaPlus}{+3.07} & \metricdelta{\textbf{44.65}}{deltaPlus}{+27.01} & \metricdelta{\textbf{65.62}}{deltaPlus}{+3.96} & \metricdelta{\textbf{63.33}}{deltaMinus}{\textminus 2.07} & \metricdelta{\textbf{64.45}}{deltaPlus}{+0.98} & \metricdelta{\textbf{168.76}}{deltaPlus}{+24.07} \\
\midrule
\rowcolor{black!7}[0pt][0pt]\multicolumn{10}{@{}c@{}}{\emph{III. Reasoning Effort within Sol and Astra (Prompt)}} \\
GPT-6 Sol (Medium) & Prompt & 17.00 & 10.39 & 12.90 & 210.96 & 4.85 & 2.06 & 2.89 & 974.72 \\
GPT-6 Sol (Xhigh) & Prompt & \textbf{17.79} & \textbf{12.72} & \textbf{14.83} & \textbf{123.08} & \textbf{30.76} & \textbf{21.56} & \textbf{25.35} & \textbf{490.34} \\
\cmidrule(lr){1-10}
GPT-6 Astra (Medium) & Prompt & 62.68 & 56.25 & 59.29 & 28.49 & 60.99 & 61.69 & 61.34 & \textbf{12.03} \\
GPT-6 Astra (Xhigh) & Prompt & \textbf{62.71} & \textbf{56.49} & \textbf{59.44} & \textbf{17.64} & \textbf{61.65} & \textbf{65.40} & \textbf{63.47} & 144.69 \\
\bottomrule
\end{tabular}
}
\end{table*}
\begin{figure*}[t]
  \centering
  \includegraphics[width=\textwidth]{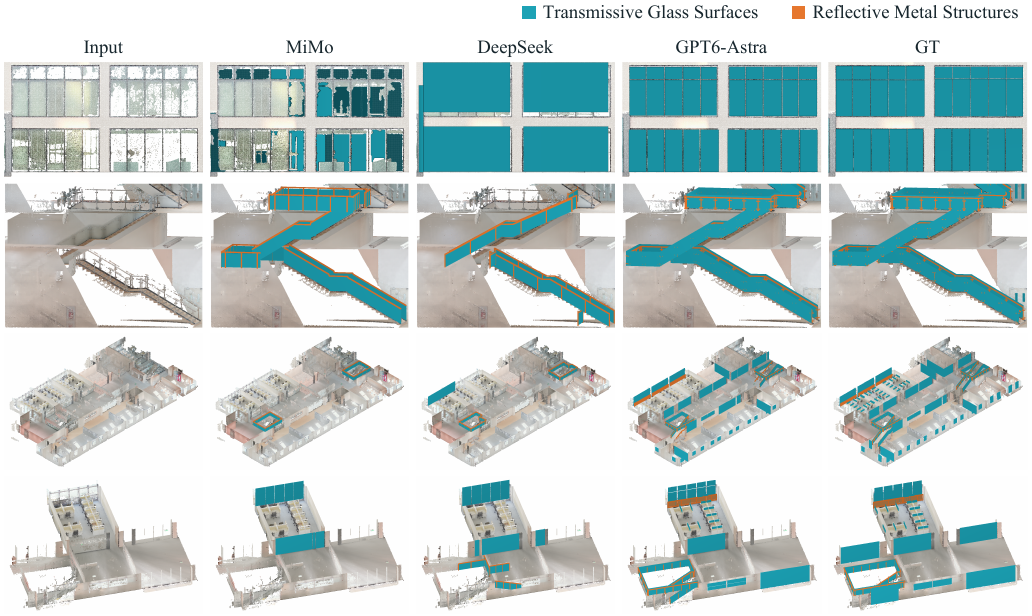}%
  \caption{Agent reconstruction with tool access using \emph{MiMo v2.6 Pro} (Default),
  \emph{DeepSeek v4.1 Flash} (High), and \emph{GPT-6 Astra} (Medium).
  Rows show four lower-left facade window bays, a stairwell, a third-floor hall,
  and an office with corridor. Each row uses the same view and spatial bounds
  for the input, all methods, and ground truth.}
  \label{fig:company-comparison}
\end{figure*}

\paragraph{Evaluation metrics.}
The non-agent baselines predict either glass depth or completed scene geometry,
rather than separate point clouds for glass and reflective bars.
We therefore compare their outputs with agent reconstructions in depth space,
rendering geometry into the same camera views where needed.
Evaluation is restricted to the visible glass and reflective-bar regions
defined by the reference annotations.
GlassRecon processes full RGB views without cropping to the reference regions.
We average absolute relative error (AbsRel) and threshold accuracy $\delta_1$
across \mbox{the evaluated frames}.

For the agent comparison, we report precision, recall, and F1~\cite{tanksandtemples,amultiviewstereobenchmark} at
$\tau=2\,\mathrm{cm}$, together with symmetric Chamfer distance (CD, in
centimeters). Fixed evaluation regions, metric formulas, and handling of
empty predictions are detailed in the supplementary material.

\subsection{Comparison with Non-Agent Methods}\label{sec:specialized}
Table~\ref{tab:baseline_depth} compares depth reconstruction in indoor and
outdoor scenes. Fig.~\ref{fig:baseline_comparison} provides qualitative examples.
\emph{GPT-6 Astra} achieves the lowest Combined AbsRel and highest $\delta_1$ in both
scene groups. \emph{DeepSeek}, however, has higher Combined AbsRel than the evaluated
non-agent methods in both groups, despite higher $\delta_1$.
Agent-based reconstruction therefore depends strongly on the selected model.
GlassRecon reconstructs only glass, so its Combined entries repeat its glass
scores rather than evaluating both materials. We next examine differences
across agents and the effects of tool access and reasoning effort using
3D surface metrics.

\subsection{Agent Comparison and Analysis}\label{sec:agent_results}

Table~\ref{tab:main} compares representative Prompt models, their Tool
counterparts, and GPT-6 model variants and reasoning settings.
Figure~\ref{fig:company-comparison} compares \emph{MiMo}, \emph{DeepSeek}, and \emph{GPT-6 Astra}
with tool access in four scene regions.

\paragraph{Differences across models.}
Model choice strongly affects recovered surface coverage. The pane boundaries
and connected rails in Fig.~\ref{fig:company-comparison} show the practical
advantage of agents that turn observations into more complete geometry.

\paragraph{Effect of tools.}
Tools help strong reconstruction agents, but do not by themselves resolve
visual reasoning failures. \emph{GPT-6 Astra} Xhigh improves glass and metal F1 by 3.07
and 0.98 percentage points. Outside \emph{GPT-6 Astra}, the response is mixed: \emph{MiMo} gains
11.93 points on glass but loses 8.46 on metal. \emph{GLM} improves both, while
\emph{DeepSeek} and \emph{Gemini} decline. Across all nine pairs in the supplementary inventory,
glass F1 improves in four and metal F1 in six. The toolkit is most useful when an
agent can choose reliable measurements and verify the resulting geometry.

\paragraph{Model variants and reasoning effort.}
The difference between \emph{GPT-6 Astra} and \emph{Sol} is larger than the change from Medium
to Xhigh within either model. Under Prompt, \emph{GPT-6 Astra} Medium reaches 59.29\%
glass F1 compared with \emph{Sol} Medium's 12.90\%. Increasing effort changes these
to 59.44\% and 14.83\%, respectively. More reasoning can improve a model's
coverage, but does not substitute for a stronger underlying reconstruction
capability.

\paragraph{Time and tokens.}
Table~\ref{tab:gpt_runtime} compares GPT variants under the shared Codex
implementation. \emph{GPT-6 Astra} uses more time and tokens than \emph{Sol}, accompanying a
much larger improvement in reconstruction quality than increasing reasoning
effort within either family. Tool access improves \emph{GPT-6 Astra} Medium's F1 at
nearly unchanged time, but increases its token use. Conversely, \emph{Sol} Xhigh
with Tool consumes more time and tokens while its glass F1 decreases.
Tools can therefore improve the accuracy--time trade-off for a capable
model, but more computation alone does not ensure reliable reconstruction.
Recorded tokens include cached input and are not normalized inference cost.

\begin{table}[t]
\centering
\fontsize{9}{10.5}\selectfont
\setlength{\tabcolsep}{3pt}
\renewcommand{\arraystretch}{1.08}
\caption{Runtime and token used under Codex, averaged over eight scenes. Tokens include cached input.}
\label{tab:gpt_runtime}
\begin{tabular}{@{}lcrr@{}}
\toprule
Model (Reasoning) & Mode & Minutes$\downarrow$ & Tokens (M)$\downarrow$ \\
\midrule
GPT-6 Sol (Medium) & Prompt & 10.81 & 4.11 \\
GPT-6 Sol (Medium) & Tool & \textbf{9.48} & \underline{3.62} \\
GPT-6 Sol (Xhigh) & Prompt & \underline{10.66} & \textbf{3.15} \\
GPT-6 Sol (Xhigh) & Tool & 16.03 & 6.79 \\
GPT-6 Astra (Medium) & Prompt & 34.58 & 6.48 \\
GPT-6 Astra (Medium) & Tool & 34.74 & 9.05 \\
GPT-6 Astra (Xhigh) & Prompt & 31.91 & 7.00 \\
GPT-6 Astra (Xhigh) & Tool & 34.15 & 8.84 \\
\bottomrule
\end{tabular}

\end{table}

\subsection{Failure Cases}\label{sec:failures}
\begin{figure}[!t]
  \centering
  \includegraphics[width=\columnwidth]{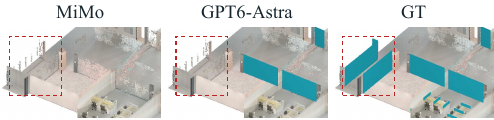}%
  \caption{Failure cases with Tool in Partitioned Hall. \emph{MiMo} omits the glass
  partitions. \emph{GPT-6 Astra} Xhigh still misses the boxed region. All panels share
  the raw-scan context.}
  \label{fig:failure_cases}
\end{figure}

\paragraph{Observation planning.}
\emph{MiMo} with Tool omits the glass partitions in Fig.~\ref{fig:failure_cases}.
In Library, its report also leaves an arcade wall unreconstructed because
glass and openings remain ambiguous. These omissions motivate selecting
views that resolve uncertain structures.

\paragraph{Result inspection.}
\emph{GPT-6 Astra} Xhigh with Tool raises glass F1 from 59.44\% to 62.50\%, but CD increases
from 17.64 to 44.65\,cm. Partitioned Hall has a 6.30\,cm prediction-to-reference
distance versus 253.32\,cm in reverse: local accuracy can coexist with
extensive omissions (Fig.~\ref{fig:failure_cases}).
Figure~\ref{fig:company-comparison} also shows that a recovered facade plane
can still miss pane divisions. Inspection should therefore check scene-wide
coverage and physical boundaries alongside the accuracy of local surface fitting.

\section{Conclusion}\label{sec:conclusion}
\bench{} combines real-world RGB and LiDAR observations, annotated surface instances,
and geometric tools callable by existing agents. \emph{GPT-6 Astra} outperforms the
evaluated conventional methods, while tool benefits vary across models.
Persistent omissions and boundary errors motivate better observation
planning and inspection for reliable agentic reconstruction.

\paragraph{Limitation and future work.}\label{sec:future}
Our benchmark currently focuses on planar glass and structured reflective
surfaces that facilitate reliable ground-truth annotation. In the future,
we will extend the evaluation to more \mbox{complex surface geometries}.

\pagebreak
\clearpage
{\small
\bibliographystyle{ieeenat_fullname}
\bibliography{main,supp_refs}
}
\clearpage
\appendix
\renewcommand{\theHsection}{appendix.\Alph{section}}
\captionsetup[figure]{aboveskip=\CVPRAboveCaptionSkip,belowskip=\CVPRBelowCaptionSkip}
\captionsetup[table]{aboveskip=\CVPRAboveCaptionSkip,belowskip=\CVPRBelowCaptionSkip}
\twocolumn[{%
\begin{nolinenumbers}\captionsetup{hypcap=false}\noindent\begin{minipage}{\textwidth}
\centering
\includegraphics[width=\textwidth]{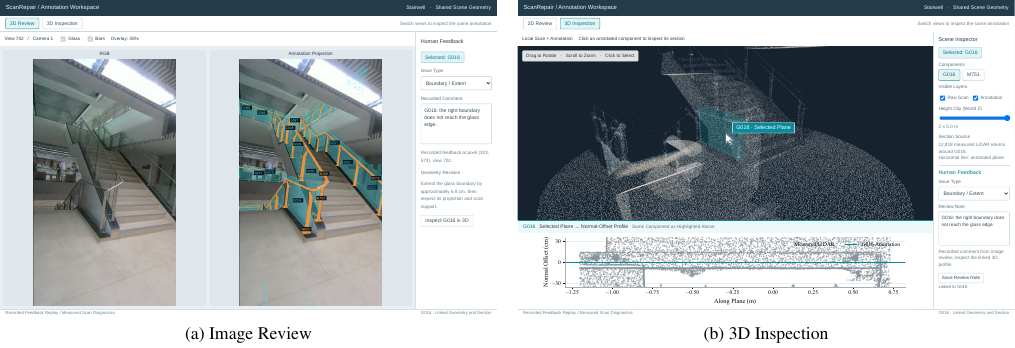}%
\captionof{figure}{Two switchable modes of our annotation workspace. (a) Image review. (b) 3D inspection: selecting a plane shows its measured scan profile; selecting a bar shows its axis-normal section.}\label{fig:supp_annotation_interface}
\end{minipage}\end{nolinenumbers}
\par\vspace{\dbltextfloatsep}
}]
\section{More Dataset Details}\label{sec:supp_dataset}
Section~\ref{sec:supp_acquisition} describes acquisition and annotation,
Section~\ref{sec:supp_validation} validates geometry, and
Sections~\ref{sec:supp_statistics}--\ref{sec:supp_rgb} report dataset statistics
and scene diversity.

\subsection{Acquisition and Annotation}\label{sec:supp_acquisition}\label{sec:supp_annotation}
\paragraph{Device and outputs.}
We use an XGRIDS Lixel L2 Pro handheld SLAM scanner
(0--120\,m, 320,000 points/s), combining a 905\,nm LiDAR
($360^\circ\!\times\!270^\circ$ field of view) and two 48\,MP panoramic
cameras ($190^\circ\!\times\!190^\circ$ field of view).
The manufacturer specifies 1\,cm post-processed relative RMSE for point
separations below 100\,m~\cite{xgrids_l2pro_specs}. Exports include colored
LAS clouds, original $4000\!\times\!3000$ RGB images, derived perspective
views, camera intrinsics and poses, and scanner trajectories.

\begin{table}[t]\centering
\begingroup\fontsize{8.2}{10.1}\selectfont\setlength{\tabcolsep}{2pt}
\caption{Validation across eight scenes (60 glass, 62 bars).}\label{tab:supp_annotation_validation}
\begin{tabular*}{\linewidth}{@{\extracolsep{\fill}}lr@{}}\toprule
Validation Measure & Error \\\midrule
Position / Normal / RMS & 5.4\,mm / $1.24^\circ$ / 5.5\,mm \\
Glass Width / Height & 0.70\% / 1.59\% \\
Bar Width / Thickness & 2.64\% / 3.22\% \\
\bottomrule\end{tabular*}\par\endgroup

\end{table}
\begin{table*}[t]\centering
\begingroup\centering\fontsize{8}{9.5}\selectfont
\setlength{\tabcolsep}{1.4pt}
\caption{Dataset statistics.}\label{tab:supp_inventory}
\begin{tabular*}{\textwidth}{@{\extracolsep{\fill}}llrrrrrr@{}}\toprule
Scene & Type & ROI (m$^3$) & RGB/Views & LiDAR (M) & Glass Inst. & Bar Comp. & Glass Area (m$^2$) \\\midrule
Partitioned Hall & Indoor & 6,555.3 & 2,022/6,066 & 74.93 & 170 & 424 & 273.0 \\
Stairwell & Indoor & 3,715.4 & 448/1,344 & 26.34 & 105 & 762 & 97.6 \\
Office 1 & Indoor & 1,181.6 & 618/1,854 & 12.01 & 67 & 163 & 94.1 \\
Office 2 & Indoor & 969.2 & 532/1,596 & 11.12 & 37 & 84 & 35.2 \\
Laboratory & Indoor & 1,201.8 & 240/720 & 8.98 & 31 & 20 & 24.5 \\
Exhibition Hall & Outdoor & 34,971.4 & 778/2,334 & 85.19 & 386 & 162 & 563.1 \\
Café Frontage & Outdoor & 4,709.4 & 810/2,430 & 88.62 & 46 & 711 & 162.1 \\
Library & Outdoor & 25,647.0 & 742/2,226 & 57.30 & 538 & 3 & 948.4 \\
\midrule
Total & --- & 78,951.1 & 6,190/18,570 & 364.49 & 1,380 & 2,329 & 2198.1 \\
\bottomrule\end{tabular*}\par\endgroup

\end{table*}

\paragraph{Annotation procedure.}
For accessible glass, we fit a plane to measured returns from attached
opaque paper patches, then fill its annotated extent. For complex
or hard-to-reach targets, an agent proposes geometry and a human marks
missing structures or errors in material, position, extent, cross-section,
and connections. The workspace (Fig.~\ref{fig:supp_annotation_interface})
switches between image review and 3D inspection, with layer switching,
rotation, height clipping, and local profiles. Starting from the Prompt-mode
request (Section~\ref{sec:supp_tools}), the agent revises 3D parameters,
resamples surfaces, and regenerates review views. Final glass and bar
clouds retain instance labels at 5\,mm surface sampling.

\begin{figure}[t]\centering
\includegraphics[width=.9\linewidth]{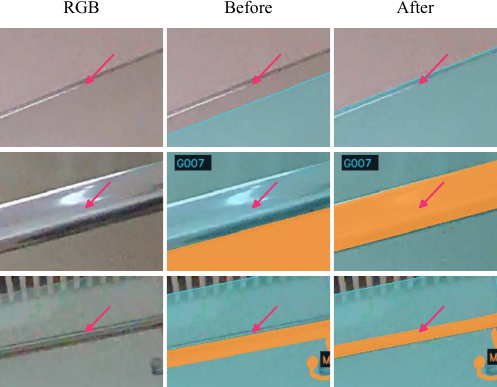}%
\caption{Human-guided extent (G014), position (M068), and diameter (M276) corrections. Arrows mark feedback locations.}\label{fig:supp_annotation_errors}
\end{figure}
\Needspace{3\baselineskip}
\paragraph{Multi-view image review for agentic annotation.}
Humans review projections from camera centers and directions beyond
those used in the agent's initial annotation
(Fig.~\ref{fig:supp_annotation_interface}(a)). After a human selects a
component and marks an error in a review image, the agent revises its
geometry and regenerates projections. Figure~\ref{fig:supp_annotation_errors}
illustrates corrections to surface extent, bar position, and bar diameter.

\paragraph{Local 3D inspection for agentic annotation.}
LiDAR constrains surface placement and cross-section. Glass profiles
plot along-plane position against signed normal offset to locate an
annotated plane among measured returns. Axis-normal bar sections compare
measured profiles with the modeled center, width, or radius. Component
selection links its 3D view and section
(Fig.~\ref{fig:supp_annotation_interface}(b)), where reviewers mark errors
and record feedback.

\subsection{Geometric Validation}\label{sec:supp_validation}
Visual agreement across image and LiDAR cues alone does not establish
metric accuracy. We validate plane position and orientation with held-out
paper returns, and finite extents and bar cross-sections with dimension
measurements. Table~\ref{tab:supp_annotation_validation} summarizes all
eight scenes.

\paragraph{Held-out patch validation.}
The paper-patch capture is held out for validation and excluded from surface annotation and fitting. We rigidly register it to the scan using architecture outside the target glass,
then transform its returns and rotate the patch normal. We measure the
patch centroid's distance to the annotation plane and the acute angle
between their normals.
Signed point-to-plane distances $d_i$ for $N$ aligned returns quantify
plane offset and scatter:
\begin{equation}
 { e_{\mathrm{RMS}}=\Bigl(N^{-1}\sum_{i=1}^{N}d_i^2\Bigr)^{1/2}.}
\end{equation}

\paragraph{Dimension validation.}
Glass width/height and bar width/thickness errors are
$100|d_a-d_r|/d_r$, comparing annotated dimension $d_a$ with reference
measurement $d_r$.
\rev{These measurements complement plane alignment: glass width and height
assess finite surface extent, while bar width and thickness assess
cross-section size.}

\paragraph{Sampling.}
We sample $N_{sc}=\min(\lceil0.1M_{sc}\rceil,10)$ instances per scene
and category with $M_{sc}$ instances. \rev{Across the eight scenes,
validation includes patch and dimension checks for 60 glass instances,
along with cross-section measurements for 62 reflective bar instances.}

\begin{figure}[t]\centering
\includegraphics[width=.9\columnwidth,trim=0 4bp 0 0,clip]{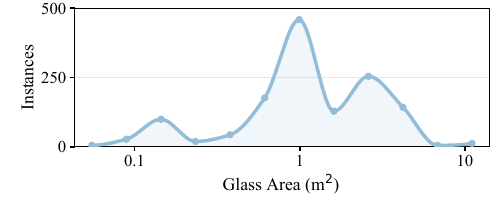}%
\captionsetup{skip=5pt}
\caption{Glass-instance counts across surface-area bins.}\label{fig:supp_statistics}
\end{figure}
\begin{figure*}[tp]\centering
\includegraphics[width=\textwidth,height=7.2in,keepaspectratio]{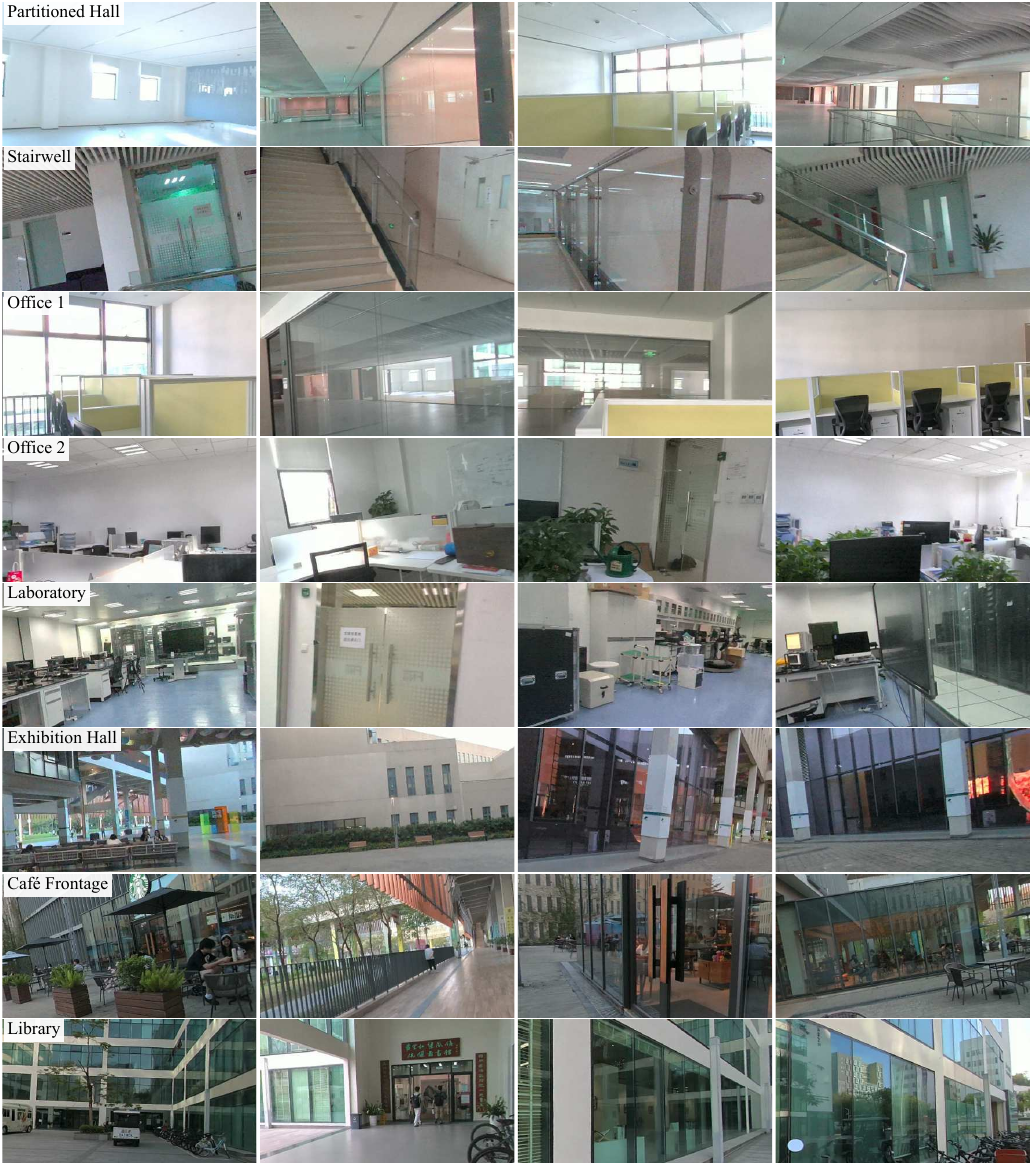}%
\caption{Scene appearance in captured RGB views. Each row shows one scene, labeled in its first image; columns show different viewpoints.}\label{fig:supp_rgb_overview}
\end{figure*}

\Needspace{6\baselineskip}
\subsection{Dataset Statistics}\label{sec:supp_statistics}
Table~\ref{tab:supp_inventory} summarizes five indoor and three outdoor
scenes. ROI volume is the union of evaluation boxes, counting overlaps
once (Section~\ref{sec:supp_points}). Figure~\ref{fig:supp_statistics}
plots glass-instance areas.

\subsection{Scene Overview}\label{sec:supp_rgb}
Figure~\ref{fig:supp_rgb_overview} shows four complementary views of each scene.

\clearpage

\clearpage
\twocolumn[{%

\begin{nolinenumbers}\captionsetup{hypcap=false}\noindent\begin{minipage}{\textwidth}
\centering
\includegraphics[width=.97\textwidth]{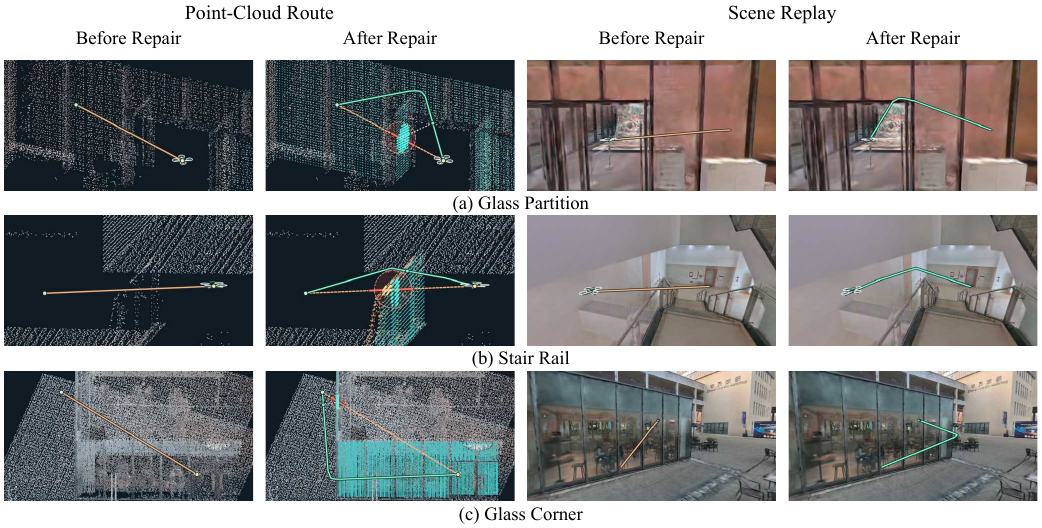}%
\captionof{figure}{Navigation replays before and after repair. Left: point-cloud routes; right: corresponding scene replays. Orange and green denote the original and repaired-map routes.}\label{fig:supp_navigation}
\par\addvspace{\floatsep}
\includegraphics[width=.97\textwidth]{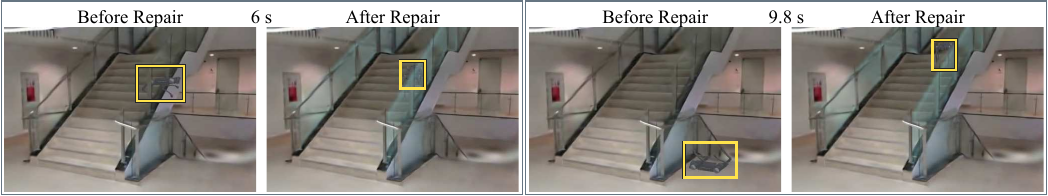}%
\captionof{figure}{Stair traversal at two matched timestamps, before repair (left) and after repair (right). Yellow boxes mark the robot. Each frame groups the before/after pair at one timestamp.}\label{fig:supp_stair_application}

\end{minipage}\end{nolinenumbers}
\par\vspace{\dbltextfloatsep}
}]

\section{Downstream Applications}\label{sec:supp_applications}
Repaired surfaces restore physical boundaries that can be visible in RGB but absent from a LiDAR map. We illustrate their downstream use with paired navigation replays and a stair-traversal animation.

\subsection{Navigation Around Missing Obstacles}\label{sec:supp_navigation_application}
Figure~\ref{fig:supp_navigation} shows three navigation examples, pairing
point-cloud routes with corresponding scene replays. Before repair, the
routes pass through the locations of a glass partition, a stair rail, and
a glass corner. With the repaired geometry visible, the corresponding
routes detour around these structures. The examples connect geometric
completion to obstacle representation: a gap in measured returns need
not be a traversable opening.

\subsection{Stair Traversal}\label{sec:supp_stair_traversal}
Figure~\ref{fig:supp_stair_application} shows matched times from the paired
robot animation. In the before-repair sequence, the robot crosses the
stair-side boundary and falls; in the after-repair sequence, it remains
on the stair flight. Together with the navigation examples, this illustrates
why reconstructing glass and reflective members matters for a usable
scene representation. These qualitative examples motivate using repaired
geometry as the map input to navigation and collision checking.

\clearpage
\twocolumn[{%
\begin{nolinenumbers}\captionsetup{hypcap=false}\noindent\begin{minipage}{\textwidth}\centering
\noindent\begin{minipage}{\textwidth}\captionsetup{type=table}\begingroup\centering\fontsize{8.5}{10.2}\selectfont\setlength{\tabcolsep}{4pt}
\caption{GlassGuard and agent reconstructions. Point-cloud precision, recall, and F1 use shared ROIs and a distance threshold of $\tau=2$\,cm.}\label{tab:supp_glassguard_points}\label{tab:supp_glassguard_depth}
\begin{tabular*}{\textwidth}{@{\extracolsep{\fill}}lrrrrrrrr@{}}\toprule
 & \multicolumn{4}{c}{3D Glass Surfaces} & \multicolumn{2}{c}{Indoor Depth} & \multicolumn{2}{c}{Outdoor Depth} \\
\cmidrule(lr){2-5}\cmidrule(lr){6-7}\cmidrule(l){8-9}
Method & Precision$\uparrow$ & Recall$\uparrow$ & F1$\uparrow$ & CD$\downarrow$ & AbsRel$\downarrow$ & $\delta_1\uparrow$ & AbsRel$\downarrow$ & $\delta_1\uparrow$ \\\midrule
DeepSeek & 12.54 & \underline{9.70} & 10.94 & \underline{163.65} & \underline{1.3706} & \underline{61.60} & \underline{0.5715} & \underline{80.42} \\
GlassGuard & \underline{36.20} & 7.27 & \underline{12.10} & 192.07 & 1.5000 & 58.01 & 0.6422 & 75.78 \\
GPT6-Astra & \textbf{66.28} & \textbf{61.95} & \textbf{64.04} & \textbf{29.36} & \textbf{0.3459} & \textbf{90.48} & \textbf{0.0417} & \textbf{98.32} \\
\bottomrule\end{tabular*}\par\endgroup
\end{minipage}\par\addvspace{\floatsep}
\includegraphics[width=\textwidth]{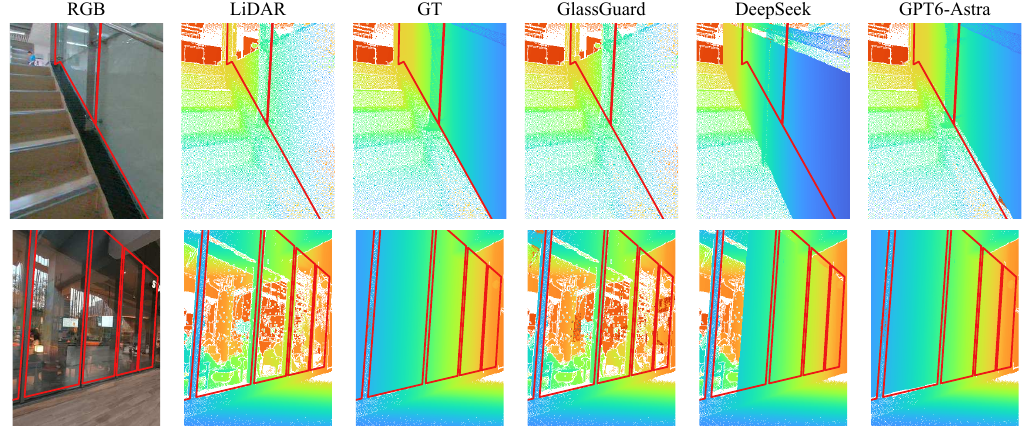}%
\captionof{figure}{GlassGuard and agent reconstructions with LiDAR context. Depth colors are shared within each row; solid red outlines mark the displayed glass targets.}\label{fig:supp_glassguard_depth}
\par\addvspace{\floatsep}
\includegraphics[width=\textwidth]{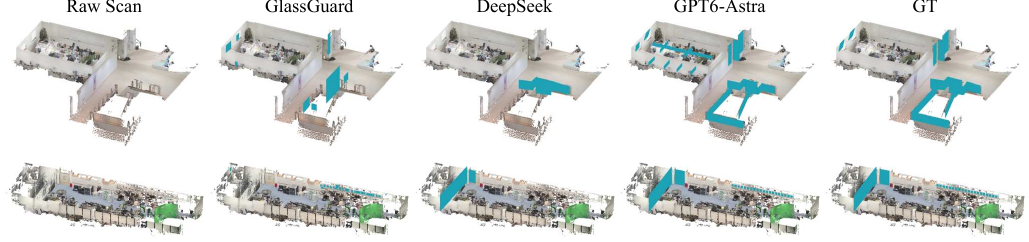}%
\captionof{figure}{3D glass recovery in Office 2 and Laboratory. Teal surfaces are overlaid on identical native-RGB scan context.}\label{fig:supp_glassguard_3d}
\end{minipage}\end{nolinenumbers}
\par\vspace{\dbltextfloatsep}
}]
\section{More Comparisons with Existing Methods}\label{sec:supp_results}\label{sec:supp_nonagent_additional}
Beyond GlassRecon, Seen2Scene, and PatchScene, we compare GlassGuard's glass planes (Section~\ref{sec:supp_glassguard}) and PriorDA/LDCM depth completion (Section~\ref{sec:supp_completion}) using public code and released weights~\cite{glassguard,priorda,ldcm}.

\subsection{GlassGuard: Surface Reconstruction}\label{sec:supp_glassguard}
We compare GlassGuard with \emph{DeepSeek v4.1 Flash} (High) and \emph{GPT-6 Astra} (Medium), using the recorded Tool-mode outputs for both agents. All three are evaluated as 3D glass surfaces and as depth in calibrated views (Table~\ref{tab:supp_glassguard_points}).

\paragraph{Implementation.}
The scan's $Z$ axis defines gravity-level cameras. Measured points retained in 5\,cm voxels provide
local geometric support within 10\,m, extended to 20\,m for Café Frontage
and Library. Segmentation, plane fitting, finite-boundary estimation, and
cross-frame tracking produce world-coordinate quadrilaterals. Their
horizontal-segment/vertical-bound parameterization represents upright glass.
We triangulate surfaces for depth rendering and sample them at 5\,mm for 3D evaluation (Section~\ref{sec:supp_protocol}).

\clearpage
\twocolumn[{%
\begin{nolinenumbers}\captionsetup{hypcap=false}\noindent\begin{minipage}{\textwidth}\centering
\includegraphics[width=\textwidth]{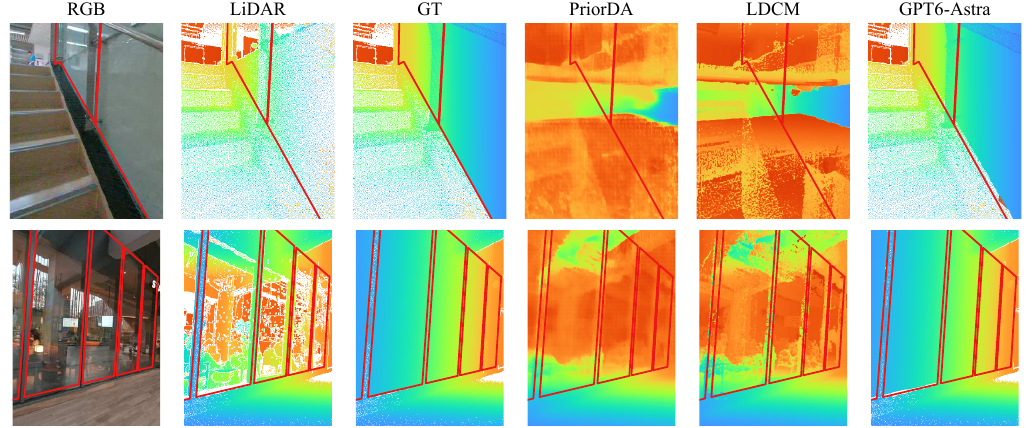}%
\captionof{figure}{Depth completion compared with GPT6-Astra. Views and depth colors match Figure~\ref{fig:supp_glassguard_depth}.}\label{fig:supp_depth_visuals}
\end{minipage}\end{nolinenumbers}
\par\vspace{\dbltextfloatsep}
}]
\paragraph{Results.}
GlassGuard reaches 36.20\% precision but only 7.27\% recall,
indicating limited surface recovery. Its glass-depth threshold accuracy
also trails both agents indoors and outdoors. GPT6-Astra improves recall and
precision. Figures~\ref{fig:supp_glassguard_depth}
and~\ref{fig:supp_glassguard_3d} show misplaced and missing surfaces.

\subsection{PriorDA and LDCM: Depth Completion}\label{sec:supp_completion}
Both methods receive RGB and sparse LiDAR depth, obtained by retaining
one measured point per 2\,cm voxel and projecting the nearest positive
camera-axis depth within 0.1--80\,m. Unobserved pixels are zero. Released
PriorDA v1.1 and LDCM produce metric depth without reference-based scale fitting.
\begin{table}[t]\centering\begingroup\centering
\caption{Depth completion compared with Tool-mode agents.}\label{tab:supp_additional_depth}
\resizebox{\columnwidth}{!}{%
\begin{tabular}{@{}l cc cc cc@{}}\toprule
Method & \multicolumn{2}{c}{Glass} & \multicolumn{2}{c}{Bar} & \multicolumn{2}{c}{Combined} \\
\cmidrule(lr){2-3}\cmidrule(lr){4-5}\cmidrule(lr){6-7}
 & AbsRel$\downarrow$ & $\delta_1\uparrow$ & AbsRel$\downarrow$ & $\delta_1\uparrow$ & AbsRel$\downarrow$ & $\delta_1\uparrow$ \\\midrule
\rowcolor{black!7}[0pt][0pt]\multicolumn{7}{@{}c@{}}{\emph{I. Indoor Scenes}} \\
PriorDA & \underline{1.3223} & 24.20 & 0.8742 & 23.06 & \underline{1.3048} & 24.73 \\
LDCM & 1.3507 & 29.22 & 0.9115 & 28.61 & 1.3321 & 29.97 \\
DeepSeek & 1.3706 & \underline{61.60} & \underline{0.1091} & \underline{87.11} & 1.3298 & \underline{62.75} \\
GPT6-Astra & \textbf{0.3459} & \textbf{90.48} & \textbf{0.0570} & \textbf{92.77} & \textbf{0.3334} & \textbf{90.81} \\
\midrule
\rowcolor{black!7}[0pt][0pt]\multicolumn{7}{@{}c@{}}{\emph{II. Outdoor Scenes}} \\
PriorDA & 0.6419 & 48.93 & 0.5378 & 40.09 & 0.6625 & 47.20 \\
LDCM & 0.6045 & 61.03 & 0.4625 & 58.25 & 0.6164 & 61.44 \\
DeepSeek & \underline{0.5715} & \underline{80.42} & \underline{0.3270} & \underline{64.63} & \underline{0.5145} & \underline{82.75} \\
GPT6-Astra & \textbf{0.0417} & \textbf{98.32} & \textbf{0.0805} & \textbf{90.55} & \textbf{0.0397} & \textbf{98.60} \\
\bottomrule\end{tabular}%
}\par\endgroup
\end{table}

Table~\ref{tab:supp_additional_depth} compares these networks with
\emph{DeepSeek v4.1 Flash} (High) and \emph{GPT-6 Astra} (Medium) in Tool mode under the same depth evaluation.
GPT6-Astra achieves the lowest AbsRel and highest threshold accuracy
across categories and environments. LDCM improves threshold accuracy over
PriorDA, but both remain behind the agents on this measure. DeepSeek's
indoor glass AbsRel, however, exceeds both networks.
Figure~\ref{fig:supp_depth_visuals} shows depth offsets around glass.
Returns behind a transmissive surface can steer completion toward the
background.

\section{More Qualitative Comparisons}\label{sec:supp_visuals}
\label{sec:supp_scene_visuals}
We compare whole-scene reconstructions from complementary directions. Marked regions highlight missing structures and geometric errors across views.

\begin{figure*}[p]\centering
\includegraphics[width=\textwidth]{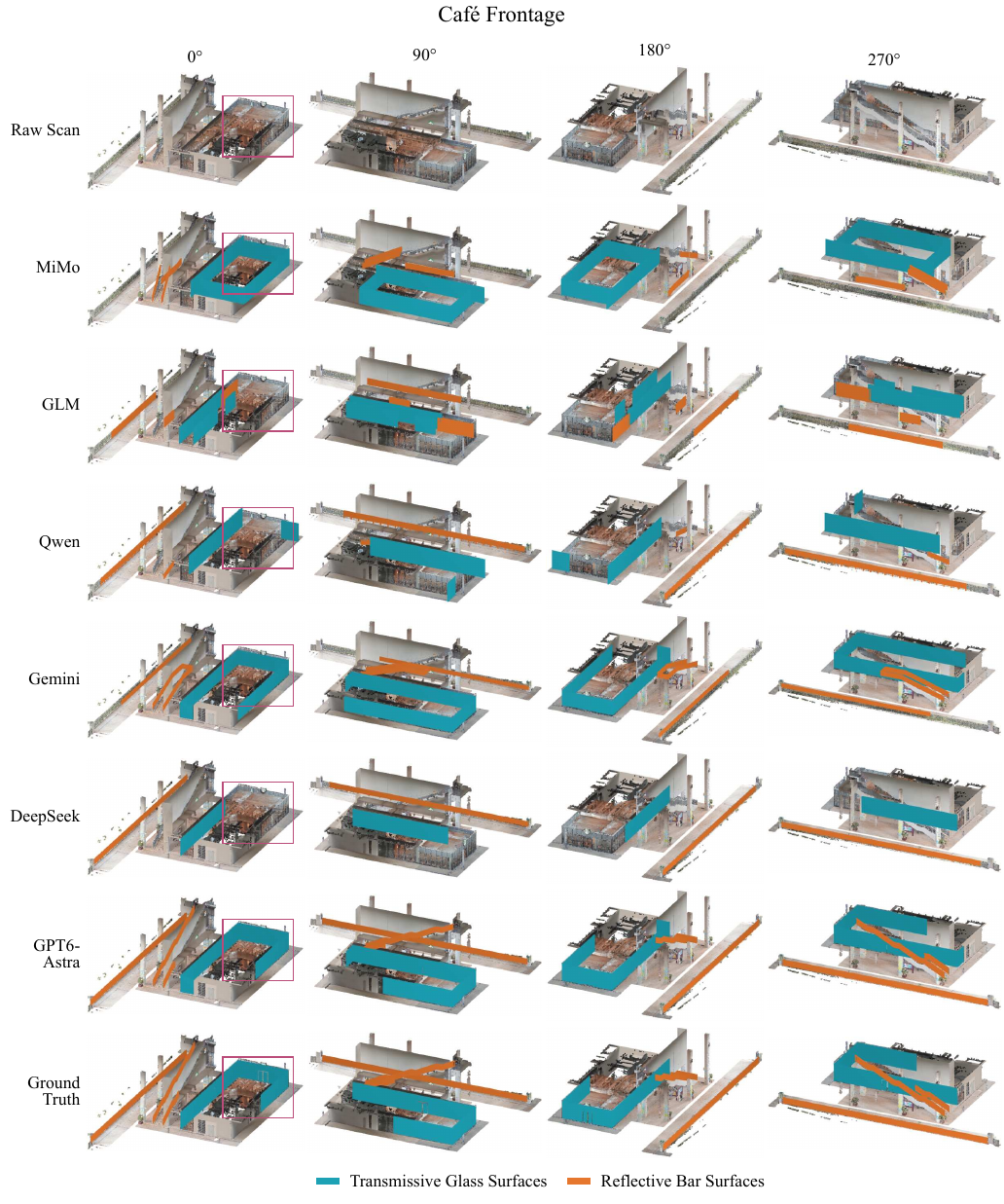}%
\captionof{figure}{Café Frontage from four directions; the box highlights the storefront corner. Each view uses the same camera, scale, and crop across methods. Native-RGB scan context, predictions, and GT retain their full height within the ROI.}\label{fig:supp_paired}
\end{figure*}

\begin{figure*}[p]\centering
\includegraphics[width=\textwidth]{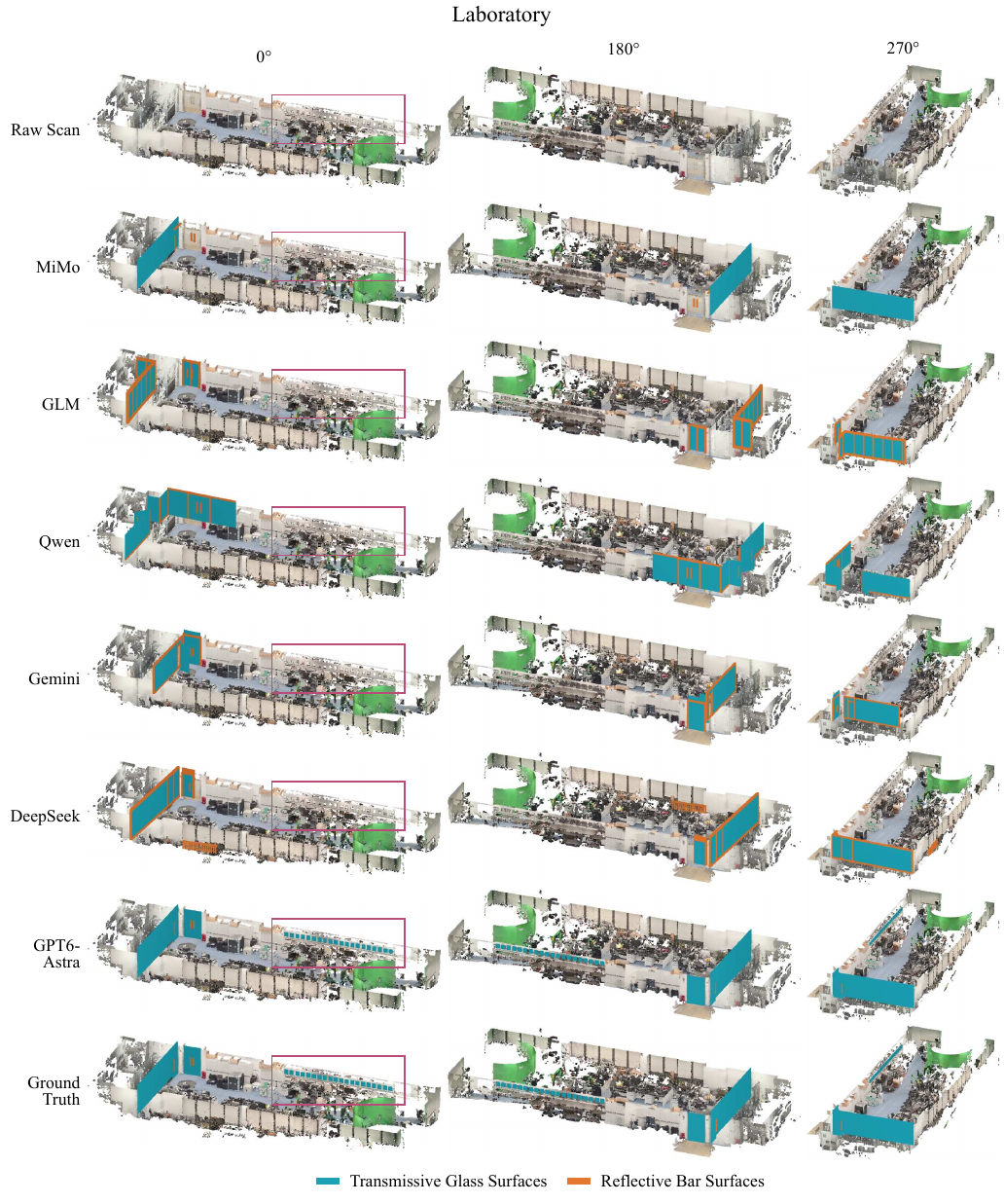}%
\captionof{figure}{Laboratory from three directions; the box highlights the narrow window band. Each view uses the same camera, scale, and crop across methods. Native-RGB scan context is cut at $z=2.1$\,m to expose the interior; predictions and GT retain their full ROI height.}\label{fig:supp_rotation}
\end{figure*}

Figures~\ref{fig:supp_paired} and~\ref{fig:supp_rotation} show whole-scene reconstructions of Café Frontage and Laboratory, complementing the main paper's qualitative examples. Café Frontage uses four viewing directions and Laboratory uses three; marked regions highlight the storefront corner and narrow window band. All models use the same toolkit: \emph{MiMo v2.6 Pro} (Default), \emph{GLM 5.3 Flash} (High), \emph{Qwen 3.8 Flash} (Xhigh), \emph{Gemini 3.8 Flash} (High), \emph{DeepSeek v4.1 Flash} (High), and \emph{GPT-6 Astra} (Medium).

Café Frontage exposes omissions in the storefront enclosure and differences in railing placement. Several models reduce the enclosure to a single long plane or omit its sides. GPT6-Astra follows the wraparound extent and railing layout more closely, while recovery of large planes still needs checks of individual members. Laboratory highlights another omission: most models recover the entrance while missing the narrow window band. GPT6-Astra recovers this band more completely. Together, the examples show why both target coverage and spatial verification matter.

\clearpage
\clearpage

\clearpage
\twocolumn[{%
\begin{nolinenumbers}\captionsetup{hypcap=false}\noindent\begin{minipage}{\textwidth}
\centering
\includegraphics[width=\textwidth]{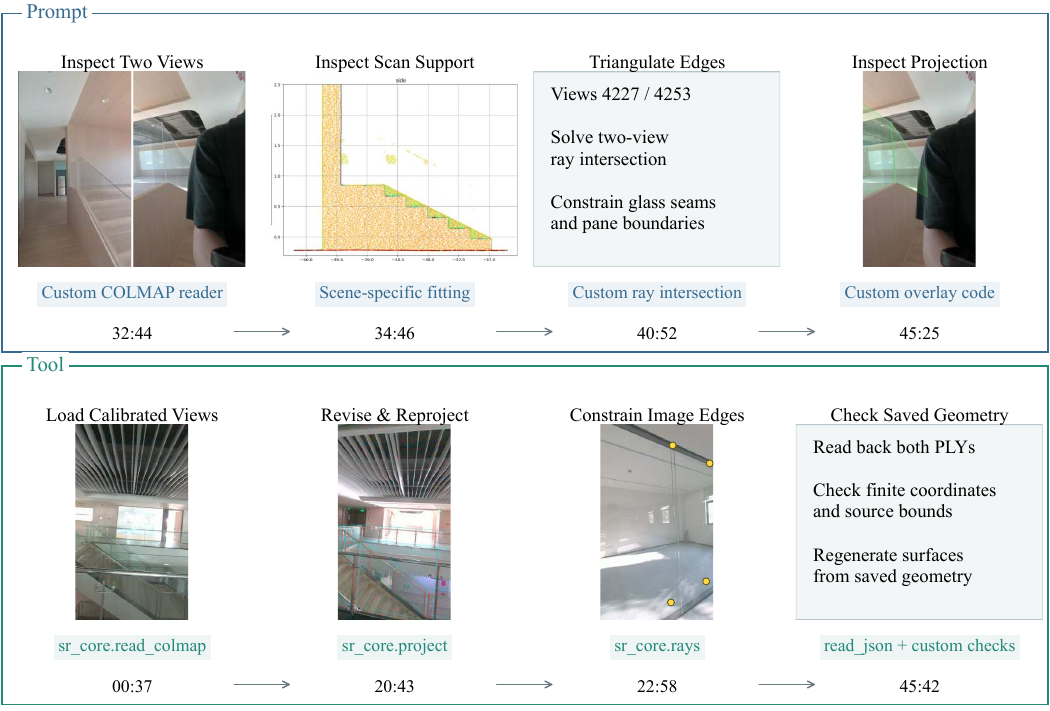}%
\captionof{figure}{Two independent autonomous GPT-6 Astra Medium runs in Partitioned Hall: Prompt (top) and Tool (bottom). Times are elapsed from the task request. Colored strips identify executed custom routines or toolkit APIs.}\label{fig:supp_trace}

\end{minipage}\end{nolinenumbers}
\par\vspace{\dbltextfloatsep}
}]

\section{More Agent Behavior Analysis}\label{sec:supp_failures}\label{sec:supp_behavior}
We trace independent Prompt and Tool runs through observation, geometric fitting, and revision to show how the agent constructs and checks a reconstruction in each mode.

\paragraph{Prompt run.}
The top row of Figure~\ref{fig:supp_trace} shows an agent implementing
camera parsing, projection, and geometry solvers itself. It inspects RGB
views and LiDAR sections of the stepped-seating glass guard, constrains
edges using ray correspondences in views 4227/4253, revises the sloped and
landing boundaries, and inspects their reprojection.

\paragraph{Tool run.}
In the bottom run, \texttt{sr\_core.read\_colmap} loads cameras,
\texttt{sr\_core.rays} constructs calibrated rays, and \texttt{sr\_core.project}
reprojects geometry. Fitting and parameter edits remain agent-written.
At 20:43, the code changes an entry offset from 2.855 to 2.938\,m and removes
entry components duplicated by the stair model. It then regenerates and
reprojects the geometry for final read-back checks. These calls support
the agent's program.

\section{More Evaluation Details}
\label{sec:supp_protocol}
We first define region-based 3D surface evaluation, including empty predictions (Section~\ref{sec:supp_points}), then describe view selection, visibility, depth metrics, and aggregation for image-space evaluation (Section~\ref{sec:supp_depth}).

\subsection{3D Surface Evaluation}\label{sec:supp_points}
\begin{figure}[t]\centering
\includegraphics[width=\columnwidth]{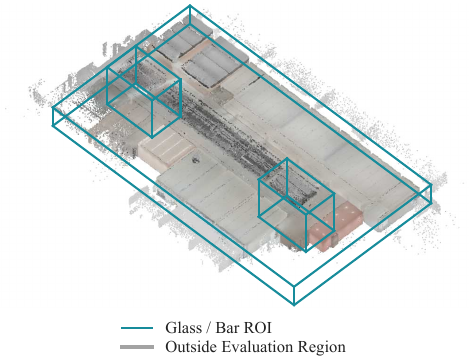}%
\caption{Example evaluation ROI in Partitioned Hall, one of the eight scenes. Teal boxes enclose the glass/bar target regions; gray points show surrounding scan returns outside evaluation.}
\label{fig:supp_roi}\end{figure}

\paragraph{Evaluation regions.}
We evaluate surveyed structures within shared scene- and category-specific
ROIs in the scan's metric frame. All points inside an ROI are scored,
including incorrect reconstructions. Figure~\ref{fig:supp_roi} contrasts
the target regions with surrounding scan coverage.

\paragraph{Metric definitions.}
Let $P_{sc},G_{sc}$ denote predicted/reference ROI points for scene $s$
and category $c$, and let $d(\mathbf x,Q)=\min_{\mathbf y\in Q}\|\mathbf x-\mathbf y\|_2$.
Precision and recall at $\tau=0.02$\,m are
\edef\ScanRepairSavedPreDisplayPenalty{\the\predisplaypenalty}
\predisplaypenalty=0
\begin{align}
 p_{sc}&=\frac{1}{|P_{sc}|}\sum_{\mathbf x\in P_{sc}}
 \mathbf1[d(\mathbf x,G_{sc})\leq\tau],\\
 r_{sc}&=\frac{1}{|G_{sc}|}\sum_{\mathbf y\in G_{sc}}
 \mathbf1[d(\mathbf y,P_{sc})\leq\tau].
\end{align}
\predisplaypenalty=\ScanRepairSavedPreDisplayPenalty\relax
Equal-scene precision, recall, and F1 (\%) are
\begin{equation}
 \bar p_c=\tfrac18\sum_s p_{sc},\quad
 \bar r_c=\tfrac18\sum_s r_{sc},\quad
 F_{1,c}=\frac{2\bar p_c\bar r_c}{\bar p_c+\bar r_c}.
\end{equation}
Set F1 to zero if both rates vanish. Accuracy $A$ and completeness $C$
give symmetric Chamfer distance:
\begin{align}
 A_{sc}&=\frac{1}{|P_{sc}|}\sum_{\mathbf x\in P_{sc}}d(\mathbf x,G_{sc}),\\
 C_{sc}&=\frac{1}{|G_{sc}|}\sum_{\mathbf y\in G_{sc}}d(\mathbf y,P_{sc}),\\
 \mathrm{CD}_{sc}&=\tfrac12(A_{sc}+C_{sc}),\quad
 \overline{\mathrm{CD}}_c=\tfrac18\sum_s\mathrm{CD}_{sc}.
\end{align}
CD is reported in centimeters.

\paragraph{Empty predictions and large CD.}
An empty prediction against a nonempty reference receives zero precision,
recall, and F1. To penalize complete failure at the scale of the evaluated
scene while keeping the score finite, we assign its directed distances and
CD the diagonal of the box enclosing the ROI union:
\begin{equation}
 D_{sc}=\left\|\max_j\mathbf u_j-\min_j\mathbf l_j\right\|_2,
\end{equation}
where $\mathbf l_j,\mathbf u_j$ are the ROI box corners. The scene remains
in the aggregate. Meter-scale ROI diagonals become large centimeter-valued
CD penalties; incomplete nonempty predictions can also incur large distances
when entire surface groups are missed. CD captures error magnitude, complementing
the threshold-based coverage and correctness measured by precision, recall, and F1.

\begin{table*}[t]\begin{nolinenumbers}\noindent\begin{minipage}{\textwidth}
\centering\fontsize{9}{11}\selectfont
\setlength{\tabcolsep}{4pt}\renewcommand{\arraystretch}{1.03}
\caption{Toolkit interfaces. Input arguments shown here are the principal
command-specific arguments. The agent selects operations according to the
scene.}
\label{tab:supp_tools}
\begin{tabularx}{\textwidth}{@{}l p{0.34\textwidth} X@{}}
\toprule
Command & Principal input & Output or check \\
\midrule
\texttt{inventory} & Data root and source-cloud role/path & Image, camera, cloud, and run ledger \\
\texttt{contacts} & Image set & Contact sheets and view identifiers \\
\texttt{crop} & Set, view, pixel box, name & Native detail with pixel-coordinate mapping \\
\texttt{mask-check} & Set and views & Mask overlays and counts, when masks are authorized \\
\texttt{cloud-check} & Source cloud, sample cap & Headers, bounds, units, and alignment diagnostics \\
\texttt{calibration-check} & Sparse tracks, observation cap & Native-image reprojection residuals \\
\texttt{fit-plane} & Cloud, 3D region, name & Supporting plane and cloud residuals \\
\texttt{triangulate} & Corresponding pixels in JSON & 3D point, residuals, and ray angles \\
\texttt{triangulate-line} & Edge samples across views in JSON & Supporting line, view consensus, intervals, overlays \\
\texttt{fit-plane-from-lines} & Distinct 3D lines in JSON & Plane, line consensus, and observability \\
\texttt{atlas} & Plane, views, planar bounds & Source and fused plane-coordinate images \\
\texttt{sample} & Geometry JSON and metric units & Category/instance surface clouds and sampling audit \\
\texttt{project} & Views and reconstructed/background clouds & Calibrated overlays and image gallery \\
\texttt{viewer} & Category clouds, background, instance metadata & Offline synchronized before/after inspection \\
\texttt{validate} & Current model and exports & Read-back, consistency, duplicates, and overlaps \\
\texttt{review} & Inspection record & Review associated with current output hashes \\
\texttt{status} & Current state, notes or stop reason & Coverage, status, and report files \\
\bottomrule
\end{tabularx}

\end{minipage}\end{nolinenumbers}\end{table*}

\subsection{Depth Evaluation}
\label{sec:supp_depth}\label{sec:supp_depth_original}\label{sec:supp_depth_additional}
\paragraph{Keyframe selection.}
To reduce redundant views, we process each virtual camera chronologically,
retaining the first frame and then one after 0.5\,m translation,
$20^\circ$ rotation, or 5\,s since the previous selection. This yields
9,645 views across eight scenes. Evaluation uses $294\!\times\!504$ pixels,
pixel-center-resized intrinsics, and original image identifiers.

\paragraph{Predicted depth conversion.}
We retain nearest positive camera-axis depth in meters. GlassRecon
supplies depth images; frozen PriorDA/LDCM depths are bilinearly resampled
without reference-based alignment. Seen2Scene/PatchScene meshes and
GlassGuard's bounded planes are triangle-rendered. Agent clouds use
one-pixel point projections with circular corner rejection.

\paragraph{Reference depth conversion.}
We render annotated glass polygons and native bar points over
0.05--100\,m. The full, designated scene LAS supplies sparse scan depth.
A $3\!\times\!3$ filter rejects measurements more than 5\,cm behind the
local minimum, producing $D_{\mathrm{scan}}$ without hole filling.
Valid scan depth below $G(u)-0.05$\,m marks foreground occlusion at pixel
$u$; such pixels and supplied perspective exclusion masks are removed.
Missing scan depth does not exclude valid reference depth. Nearest
glass/bar surfaces define disjoint category masks.

\paragraph{Metric definitions.}
For method $k$, frame $f$, and category $c\in\{g,b\}$, let $M_{fc}$ be the
visible reference mask, $G_f$ reference depth, and $\widehat D_{kf}$ predicted
depth. Depth evaluation preserves float32 arrays and scores finite positive pairs:
\begin{equation}
 V_{kfc}=\{u\in M_{fc}:G_f(u),\widehat D_{kf}(u)
                   \text{ finite and }>10^{-6}\}.
\end{equation}
For nonempty $V_{kfc}$, relative depth error and threshold accuracy are
\begin{align}
 e_{kfc}&=\frac{1}{|V_{kfc}|}\sum_{u\in V_{kfc}}
 \frac{|\widehat D_{kf}(u)-G_f(u)|}{G_f(u)},\\
 a_{kfc}&=\frac{1}{|V_{kfc}|}\sum_{u\in V_{kfc}}
 \mathbf1\!\left[\max\!\left(\frac{\widehat D_{kf}(u)}{G_f(u)},
 \frac{G_f(u)}{\widehat D_{kf}(u)}\right)<1.25\right].
\end{align}
AbsRel and $\delta_1$ (\%) omit frames without valid pairs. Combined
uses the same formulas on $M_{f,\cup}=M_{fg}\cup M_{fb}$. Each category,
including Combined, equally averages its valid frames $\mathcal F_{kc}$:
\begin{equation}
 \bar q_{kc}=\frac{1}{|\mathcal F_{kc}|}\sum_{f\in\mathcal F_{kc}}q_{kfc},
 \qquad q\in\{e,a\}.
\end{equation}
Combined averages neither the Glass/Bar columns nor scene means.
Missing predictions contribute no error term.
GlassRecon reports glass only: Bar is omitted and Combined repeats Glass.

\section{More Implementation Details}
\label{sec:supp_implementation}
Section~\ref{sec:supp_tools} details agent workspaces, requests, and tools; Section~\ref{sec:supp_nonagent_original} describes input adaptations and reconstruction pipelines for non-agent baselines.

\subsection{Agent baselines}
\label{sec:supp_tools}\label{sec:supp_solver}
\paragraph{Workspaces and requests.}
Each scene/configuration uses a fresh workspace and task session with scene
RGB, calibration, and the designated LAS. Autonomous evaluation excludes
historical reconstructions and reference annotations, scoring the first
delivered geometry before human correction. Annotation begins with the same
request and adds human feedback. The boxes provide the task/export prompt
and Tool-mode addition.

\paragraph{Toolkit interfaces.}
Table~\ref{tab:supp_tools} summarizes the 17 commands, their inputs, and their outputs.

\subsection{Non-agent baselines}\label{sec:supp_nonagent_original}

We use the public implementations and pretrained weights of
\href{https://github.com/JMamie/GlassRecon}{GlassRecon}~\cite{glassrecon},
\href{https://github.com/quan-meng/seen2scene}{Seen2Scene}~\cite{seen2scene}, and
\href{https://github.com/AFARI-Research/PatchScene}{PatchScene}~\cite{patchscene}
without additional training. The adaptations below use Section~\ref{sec:supp_depth} for evaluation.

\paragraph{GlassRecon.}
We retain official depth alignment with a DA3-Large~\cite{depthanything3}
single-image prior. Without synchronized RGB-D, we project the full SLAM
cloud using nearest depths and Section~\ref{sec:supp_depth}'s visibility filter.
Surviving measurements remain at their original pixels, without voxelization
or hole filling. Shared keyframes are processed as complete RGB images,
without glass crops; official alignment fits each prior to sensor depth.
DA3 uses a processing resolution of 504 with upper-bound resizing;
depth and sensor alignment retain its $294\!\times\!504$ grid.

\paragraph{Seen2Scene.}
Timestamp-grouped LiDAR rays are converted to a 1.1\,cm TSDF with 3.3\,cm
truncation using VDBFusion. Outer regions retain overlapping context around internal sliding-window
inference; specified disjoint cores merge their outputs. Laboratory uses two annotation-localized regions; annotations set bounds,
not completion geometry.
Partitioned Hall has 34 completed outer tiles out of 35 planned.
Evaluation uses the generated meshes without appending scan points.

\paragraph{PatchScene.}
We retain official annular expansion and overlapping-patch fusion, adapting
the input to an accumulated point-cloud map centered in local coordinates.
This performs spatial completion without scan-to-scan temporal fusion.
Tall scenes use four overlapping height bands, official horizontal
expansion, and predefined vertical cores before restoring world coordinates. Horizontal bounds follow scan extent; Library retains its full-scene surface.

\clearpage
\onecolumn\begin{nolinenumbers}\noindent\begin{minipage}{\textwidth}
\tcbinputlisting{promptbox,unbreakable,title={Reconstruction and Prediction Export (Prompt Mode)},listing file={data/supplementary_v21/prompts/reconstruction_en.txt}}
\tcbinputlisting{promptbox,unbreakable,title={Tool-Mode Addition},listing file={data/supplementary_v21/prompts/tool_en.txt}}
\end{minipage}\end{nolinenumbers}\clearpage\twocolumn

\newsavebox{\SceneWideBox}
\clearpage
\twocolumn[{%
\begin{nolinenumbers}\captionsetup{hypcap=false}\noindent\begin{minipage}{\textwidth}\captionsetup{type=table}\centering

\caption{Per-scene results at 2\,cm. Within each scene, paired columns follow the metric order in the panel title. Bold/underline mark best/second-best; red-to-green indicates better ranks within each scene/metric. M/X denote Medium/Xhigh reasoning effort; scene names follow Table~\ref{tab:supp_inventory}.}\label{tab:supp_scene_breakdown}
\noindent\begin{minipage}{\textwidth}
\centering\fontsize{9}{11}\selectfont
(a) Transmissive Glass Surfaces: Precision / Recall (\%) $\uparrow$\par\vspace{4pt}
\fontsize{8.5}{11.5}\selectfont\setlength{\tabcolsep}{1.25pt}\renewcommand{\arraystretch}{1.00}
\def\SceneWideA{
\toprule
Model & Mode & \multicolumn{2}{c}{Part. Hall} & \multicolumn{2}{c}{Stairwell} & \multicolumn{2}{c}{Office 1} & \multicolumn{2}{c}{Office 2} & \multicolumn{2}{c}{Laboratory} & \multicolumn{2}{c}{Exhib. Hall} & \multicolumn{2}{c}{Caf\'{e}} & \multicolumn{2}{c}{Library} \\
\cmidrule(lr){3-4}\cmidrule(lr){5-6}\cmidrule(lr){7-8}\cmidrule(lr){9-10}\cmidrule(lr){11-12}\cmidrule(lr){13-14}\cmidrule(lr){15-16}\cmidrule(lr){17-18}
MiMo & Prompt & \cellcolor[HTML]{EBF5EC}34.18 & \cellcolor[HTML]{F3F8F1}4.86 & \cellcolor[HTML]{FCF8F4}8.66 & \cellcolor[HTML]{FDFBF7}5.18 & \cellcolor[HTML]{FCF5F2}15.83 & \cellcolor[HTML]{FBF3EF}8.60 & \cellcolor[HTML]{F3F8F1}17.58 & \cellcolor[HTML]{FBFBF7}6.62 & \cellcolor[HTML]{F9E5E2}0.00 & \cellcolor[HTML]{F9E5E2}0.00 & \cellcolor[HTML]{FCF8F4}6.48 & \cellcolor[HTML]{FCF9F5}2.00 & \cellcolor[HTML]{FBEEEB}3.60 & \cellcolor[HTML]{FAEBE8}2.22 & \cellcolor[HTML]{FBF3EF}3.32 & \cellcolor[HTML]{FBF3EF}2.94 \\
MiMo & Tool & \cellcolor[HTML]{F3F8F1}27.49 & \cellcolor[HTML]{FBFBF7}3.72 & \cellcolor[HTML]{EBF5EC}30.99 & \cellcolor[HTML]{EFF7EF}18.11 & \cellcolor[HTML]{F3F8F1}38.88 & \cellcolor[HTML]{F3F8F1}11.14 & \cellcolor[HTML]{FBFBF7}10.48 & \cellcolor[HTML]{F3F8F1}10.24 & \cellcolor[HTML]{E0F1E5}\underline{62.23} & \cellcolor[HTML]{E0F1E5}\underline{49.47} & \cellcolor[HTML]{FBFBF7}9.66 & \cellcolor[HTML]{F9FAF5}8.78 & \cellcolor[HTML]{FBF1EE}5.54 & \cellcolor[HTML]{FBF1EE}7.47 & \cellcolor[HTML]{FCF5F2}5.32 & \cellcolor[HTML]{FCF5F2}5.59 \\
GLM & Prompt & \cellcolor[HTML]{EFF7EF}31.01 & \cellcolor[HTML]{F7FAF4}4.50 & \cellcolor[HTML]{FBFBF7}11.60 & \cellcolor[HTML]{FBF0EC}3.26 & \cellcolor[HTML]{F9E5E2}0.23 & \cellcolor[HTML]{F9E5E2}0.13 & \cellcolor[HTML]{FCF8F4}7.82 & \cellcolor[HTML]{FCF5F2}3.07 & \cellcolor[HTML]{FCF7F3}8.20 & \cellcolor[HTML]{FBF0EC}6.37 & \cellcolor[HTML]{FDFBF7}6.66 & \cellcolor[HTML]{FCF6F2}1.86 & \cellcolor[HTML]{FDFAF7}23.40 & \cellcolor[HTML]{FDFAF7}13.81 & \cellcolor[HTML]{F9E5E2}0.22 & \cellcolor[HTML]{F9E8E5}0.19 \\
GLM & Tool & \cellcolor[HTML]{F9E5E2}0.00 & \cellcolor[HTML]{F9E5E2}0.00 & \cellcolor[HTML]{F9E5E2}0.00 & \cellcolor[HTML]{F9E5E2}0.00 & \cellcolor[HTML]{FBF0EC}13.26 & \cellcolor[HTML]{F7FAF4}11.10 & \cellcolor[HTML]{F9E8E5}0.35 & \cellcolor[HTML]{F9E8E5}0.48 & \cellcolor[HTML]{F9E5E2}0.00 & \cellcolor[HTML]{F9E5E2}0.00 & \cellcolor[HTML]{F3F8F1}25.34 & \cellcolor[HTML]{F4F9F2}16.68 & \cellcolor[HTML]{F2F8F0}47.16 & \cellcolor[HTML]{F2F8F0}33.25 & \cellcolor[HTML]{FCF8F4}10.62 & \cellcolor[HTML]{FDFBF7}8.49 \\
Qwen & Prompt & \cellcolor[HTML]{FAEAE7}0.67 & \cellcolor[HTML]{F9E8E5}0.07 & \cellcolor[HTML]{FAEAE7}3.96 & \cellcolor[HTML]{FAEAE7}2.83 & \cellcolor[HTML]{F9E8E5}2.42 & \cellcolor[HTML]{F9E8E5}0.56 & \cellcolor[HTML]{FCF5F2}5.48 & \cellcolor[HTML]{FBF3EF}2.92 & \cellcolor[HTML]{F9E5E2}0.00 & \cellcolor[HTML]{F9E5E2}0.00 & \cellcolor[HTML]{FBF0EC}0.69 & \cellcolor[HTML]{FAEBE8}0.81 & \cellcolor[HTML]{FBFBF6}41.10 & \cellcolor[HTML]{FBFBF6}19.63 & \cellcolor[HTML]{EBF5EC}44.89 & \cellcolor[HTML]{EBF5EC}41.21 \\
Qwen & Tool & \cellcolor[HTML]{FBF3EF}5.44 & \cellcolor[HTML]{FDFBF7}3.35 & \cellcolor[HTML]{FDFBF7}10.68 & \cellcolor[HTML]{FCF5F2}3.97 & \cellcolor[HTML]{FBFBF7}23.81 & \cellcolor[HTML]{FCF8F4}9.42 & \cellcolor[HTML]{F9E5E2}0.26 & \cellcolor[HTML]{F9E5E2}0.21 & \cellcolor[HTML]{FAE9E5}0.86 & \cellcolor[HTML]{FAE9E5}0.94 & \cellcolor[HTML]{FAEAE7}0.61 & \cellcolor[HTML]{FAEEEA}0.84 & \cellcolor[HTML]{EDF6ED}51.50 & \cellcolor[HTML]{EDF6ED}34.70 & \cellcolor[HTML]{FDFBF7}14.33 & \cellcolor[HTML]{FCF8F4}5.73 \\
Gemini & Prompt & \cellcolor[HTML]{FAEDEA}1.99 & \cellcolor[HTML]{FCF8F4}1.88 & \cellcolor[HTML]{F9E8E5}1.74 & \cellcolor[HTML]{F9E8E5}1.14 & \cellcolor[HTML]{EFF7EF}48.01 & \cellcolor[HTML]{EFF7EF}15.12 & \cellcolor[HTML]{FBF3EF}5.30 & \cellcolor[HTML]{F7FAF4}7.37 & \cellcolor[HTML]{F9E5E2}0.00 & \cellcolor[HTML]{F9E5E2}0.00 & \cellcolor[HTML]{EBF5EC}43.77 & \cellcolor[HTML]{F0F7EF}16.70 & \cellcolor[HTML]{F9E5E2}0.00 & \cellcolor[HTML]{F9E5E2}0.00 & \cellcolor[HTML]{FBFBF7}20.68 & \cellcolor[HTML]{FBFBF7}23.49 \\
Gemini & Tool & \cellcolor[HTML]{F9E8E5}0.50 & \cellcolor[HTML]{FAEAE7}0.26 & \cellcolor[HTML]{FBF0EC}7.00 & \cellcolor[HTML]{FBF3EF}3.54 & \cellcolor[HTML]{FAEAE7}5.40 & \cellcolor[HTML]{FAEAE7}1.79 & \cellcolor[HTML]{F7FAF4}16.11 & \cellcolor[HTML]{FDFBF7}4.53 & \cellcolor[HTML]{F9E5E2}0.00 & \cellcolor[HTML]{F9E5E2}0.00 & \cellcolor[HTML]{FBF3EF}3.48 & \cellcolor[HTML]{FCF3F0}1.54 & \cellcolor[HTML]{F9E5E2}0.00 & \cellcolor[HTML]{F9E5E2}0.00 & \cellcolor[HTML]{FBF0EC}3.00 & \cellcolor[HTML]{F9E5E2}0.14 \\
DeepSeek & Prompt & \cellcolor[HTML]{FCF5F2}7.77 & \cellcolor[HTML]{FBF0EC}1.31 & \cellcolor[HTML]{FBF3EF}7.01 & \cellcolor[HTML]{FBFBF7}5.79 & \cellcolor[HTML]{FCF8F4}19.62 & \cellcolor[HTML]{FAEDEA}4.96 & \cellcolor[HTML]{FBF0EC}4.79 & \cellcolor[HTML]{FBF0EC}2.06 & \cellcolor[HTML]{F5F9F3}18.81 & \cellcolor[HTML]{FDFAF6}10.79 & \cellcolor[HTML]{FCF5F2}5.14 & \cellcolor[HTML]{FBF0ED}1.08 & \cellcolor[HTML]{F6F9F3}43.07 & \cellcolor[HTML]{F6F9F3}24.30 & \cellcolor[HTML]{F7FAF4}24.68 & \cellcolor[HTML]{F7FAF4}25.35 \\
DeepSeek & Tool & \cellcolor[HTML]{FCF8F4}8.61 & \cellcolor[HTML]{FCF5F2}1.77 & \cellcolor[HTML]{FAEDEA}5.84 & \cellcolor[HTML]{FAEDEA}2.92 & \cellcolor[HTML]{F7FAF4}24.30 & \cellcolor[HTML]{FBFBF7}10.15 & \cellcolor[HTML]{FDFBF7}8.35 & \cellcolor[HTML]{FCF8F4}4.26 & \cellcolor[HTML]{FBF3F0}7.56 & \cellcolor[HTML]{FBF3F0}6.61 & \cellcolor[HTML]{F9E5E2}0.05 & \cellcolor[HTML]{F9E5E2}0.05 & \cellcolor[HTML]{F9E5E2}0.00 & \cellcolor[HTML]{F9E5E2}0.00 & \cellcolor[HTML]{E7F4E9}45.63 & \cellcolor[HTML]{E7F4E9}51.83 \\
Sol-M & Prompt & \cellcolor[HTML]{FBFBF7}14.57 & \cellcolor[HTML]{EFF7EF}5.12 & \cellcolor[HTML]{E7F4E9}36.16 & \cellcolor[HTML]{EBF5EC}21.83 & \cellcolor[HTML]{FAEDEA}11.80 & \cellcolor[HTML]{FBF0EC}5.07 & \cellcolor[HTML]{E7F4E9}27.02 & \cellcolor[HTML]{EBF5EC}16.57 & \cellcolor[HTML]{FAECE9}6.14 & \cellcolor[HTML]{FCF7F3}8.27 & \cellcolor[HTML]{F9E8E5}0.21 & \cellcolor[HTML]{F9E5E2}0.05 & \cellcolor[HTML]{FAE8E5}1.20 & \cellcolor[HTML]{FAE8E5}0.44 & \cellcolor[HTML]{EFF7EF}38.93 & \cellcolor[HTML]{F3F8F1}25.74 \\
Sol-M & Tool & \cellcolor[HTML]{FDFBF7}9.39 & \cellcolor[HTML]{FAEDEA}1.06 & \cellcolor[HTML]{F3F8F1}18.88 & \cellcolor[HTML]{F3F8F1}13.30 & \cellcolor[HTML]{EBF5EC}49.89 & \cellcolor[HTML]{EBF5EC}21.51 & \cellcolor[HTML]{FAEAE7}2.20 & \cellcolor[HTML]{FAEDEA}1.91 & \cellcolor[HTML]{FBF0EC}6.42 & \cellcolor[HTML]{FAECE9}4.61 & \cellcolor[HTML]{FAEDEA}0.63 & \cellcolor[HTML]{FAE8E5}0.55 & \cellcolor[HTML]{FAEBE8}3.04 & \cellcolor[HTML]{FBEEEB}4.13 & \cellcolor[HTML]{FAEDEA}2.80 & \cellcolor[HTML]{FBF0EC}2.91 \\
Sol-X & Prompt & \cellcolor[HTML]{FBF0EC}5.15 & \cellcolor[HTML]{FBF3EF}1.54 & \cellcolor[HTML]{FCF5F2}7.40 & \cellcolor[HTML]{F7FAF4}6.03 & \cellcolor[HTML]{FBF3EF}14.10 & \cellcolor[HTML]{FDFBF7}9.47 & \cellcolor[HTML]{DBEFE1}\textbf{41.48} & \cellcolor[HTML]{EFF7EF}14.38 & \cellcolor[HTML]{E5F3E8}32.79 & \cellcolor[HTML]{E5F3E8}34.69 & \cellcolor[HTML]{EFF7EF}28.08 & \cellcolor[HTML]{ECF6EC}23.00 & \cellcolor[HTML]{FCF4F1}12.68 & \cellcolor[HTML]{FCF7F4}12.03 & \cellcolor[HTML]{FAEAE7}0.61 & \cellcolor[HTML]{FAEDEA}0.64 \\
Sol-X & Tool & \cellcolor[HTML]{F7FAF4}24.58 & \cellcolor[HTML]{EBF5EC}11.97 & \cellcolor[HTML]{F7FAF4}12.69 & \cellcolor[HTML]{FCF8F4}4.47 & \cellcolor[HTML]{FDFBF7}21.86 & \cellcolor[HTML]{FCF5F2}9.12 & \cellcolor[HTML]{FAEDEA}2.64 & \cellcolor[HTML]{FAEAE7}1.23 & \cellcolor[HTML]{F0F7EF}19.78 & \cellcolor[HTML]{F5F9F3}12.37 & \cellcolor[HTML]{F7FAF4}9.74 & \cellcolor[HTML]{FDFCF8}5.74 & \cellcolor[HTML]{FCF7F4}15.44 & \cellcolor[HTML]{FCF4F1}10.78 & \cellcolor[HTML]{F9E8E5}0.37 & \cellcolor[HTML]{FAEAE7}0.25 \\
Astra-M & Prompt & \cellcolor[HTML]{DFF1E4}\underline{81.66} & \cellcolor[HTML]{E3F2E6}50.80 & \cellcolor[HTML]{DBEFE1}\textbf{80.18} & \cellcolor[HTML]{DBEFE1}\textbf{77.02} & \cellcolor[HTML]{E7F4E9}69.55 & \cellcolor[HTML]{E3F2E6}52.57 & \cellcolor[HTML]{EFF7EF}19.02 & \cellcolor[HTML]{E7F4E9}17.37 & \cellcolor[HTML]{FDFAF6}12.91 & \cellcolor[HTML]{FAFBF6}12.29 & \cellcolor[HTML]{DBEFE1}\textbf{82.92} & \cellcolor[HTML]{DFF1E4}\underline{73.24} & \cellcolor[HTML]{E9F4EA}82.43 & \cellcolor[HTML]{E4F2E7}96.15 & \cellcolor[HTML]{E3F2E6}72.80 & \cellcolor[HTML]{E3F2E6}70.55 \\
Astra-M & Tool & \cellcolor[HTML]{E3F2E6}81.29 & \cellcolor[HTML]{DBEFE1}\textbf{64.76} & \cellcolor[HTML]{DFF1E4}\underline{65.57} & \cellcolor[HTML]{DFF1E4}\underline{66.79} & \cellcolor[HTML]{E3F2E6}75.51 & \cellcolor[HTML]{DFF1E4}\underline{53.75} & \cellcolor[HTML]{E3F2E6}28.03 & \cellcolor[HTML]{DFF1E4}\underline{27.32} & \cellcolor[HTML]{EBF5EC}25.73 & \cellcolor[HTML]{EBF5EC}26.25 & \cellcolor[HTML]{E3F2E6}76.57 & \cellcolor[HTML]{E4F2E7}67.18 & \cellcolor[HTML]{DBEFE1}\textbf{86.75} & \cellcolor[HTML]{E9F4EA}95.34 & \cellcolor[HTML]{DBEFE1}\textbf{90.81} & \cellcolor[HTML]{DBEFE1}\textbf{94.20} \\
Astra-X & Prompt & \cellcolor[HTML]{DBEFE1}\textbf{83.66} & \cellcolor[HTML]{DFF1E4}\underline{62.84} & \cellcolor[HTML]{EFF7EF}21.22 & \cellcolor[HTML]{E7F4E9}22.36 & \cellcolor[HTML]{DBEFE1}\textbf{88.40} & \cellcolor[HTML]{DBEFE1}\textbf{55.06} & \cellcolor[HTML]{DFF1E4}\underline{39.01} & \cellcolor[HTML]{DBEFE1}\textbf{34.17} & \cellcolor[HTML]{FAFBF6}18.67 & \cellcolor[HTML]{F0F7EF}18.76 & \cellcolor[HTML]{DFF1E4}\underline{81.76} & \cellcolor[HTML]{DBEFE1}\textbf{79.56} & \cellcolor[HTML]{E4F2E7}85.03 & \cellcolor[HTML]{E0F1E4}\underline{96.23} & \cellcolor[HTML]{DFF1E4}\underline{83.91} & \cellcolor[HTML]{DFF1E4}\underline{82.97} \\
Astra-X & Tool & \cellcolor[HTML]{E7F4E9}80.42 & \cellcolor[HTML]{E7F4E9}39.96 & \cellcolor[HTML]{E3F2E6}57.66 & \cellcolor[HTML]{E3F2E6}64.62 & \cellcolor[HTML]{DFF1E4}\underline{76.90} & \cellcolor[HTML]{E7F4E9}51.59 & \cellcolor[HTML]{EBF5EC}25.79 & \cellcolor[HTML]{E3F2E6}24.38 & \cellcolor[HTML]{DBEFE1}\textbf{97.55} & \cellcolor[HTML]{DBEFE1}\textbf{98.11} & \cellcolor[HTML]{E7F4E9}73.09 & \cellcolor[HTML]{E8F4EA}65.43 & \cellcolor[HTML]{E0F1E4}\underline{85.60} & \cellcolor[HTML]{DBEFE1}\textbf{97.20} & \cellcolor[HTML]{F3F8F1}31.50 & \cellcolor[HTML]{EFF7EF}33.18 \\
\bottomrule
}
\sbox{\SceneWideBox}{\begin{tabular}{@{}lc*{8}{rr}@{}}\SceneWideA\end{tabular}}
\typeout{SCENEWIDE A natural=\the\wd\SceneWideBox, available=\the\linewidth}
\ifdim\wd\SceneWideBox>\linewidth
\resizebox{\linewidth}{\height}{\usebox{\SceneWideBox}}%
\else
\begin{tabular*}{\linewidth}{@{\extracolsep{\fill}}lc*{8}{rr}@{}}\SceneWideA\end{tabular*}%
\fi
\end{minipage}\par\vspace{12pt}
\noindent\begin{minipage}{\textwidth}
\centering\fontsize{9}{11}\selectfont
(b) Transmissive Glass Surfaces: F1 (\%) $\uparrow$ / CD (cm) $\downarrow$\par\vspace{4pt}
\fontsize{8.5}{11.5}\selectfont\setlength{\tabcolsep}{1.25pt}\renewcommand{\arraystretch}{1.00}
\def\SceneWideB{
\toprule
Model & Mode & \multicolumn{2}{c}{Part. Hall} & \multicolumn{2}{c}{Stairwell} & \multicolumn{2}{c}{Office 1} & \multicolumn{2}{c}{Office 2} & \multicolumn{2}{c}{Laboratory} & \multicolumn{2}{c}{Exhib. Hall} & \multicolumn{2}{c}{Caf\'{e}} & \multicolumn{2}{c}{Library} \\
\cmidrule(lr){3-4}\cmidrule(lr){5-6}\cmidrule(lr){7-8}\cmidrule(lr){9-10}\cmidrule(lr){11-12}\cmidrule(lr){13-14}\cmidrule(lr){15-16}\cmidrule(lr){17-18}
MiMo & Prompt & \cellcolor[HTML]{EFF7EF}8.51 & \cellcolor[HTML]{FBF0EC}365.65 & \cellcolor[HTML]{FDFBF7}6.48 & \cellcolor[HTML]{FBFBF7}105.48 & \cellcolor[HTML]{FBF3EF}11.14 & \cellcolor[HTML]{F7FAF4}144.67 & \cellcolor[HTML]{F7FAF4}9.62 & \cellcolor[HTML]{FCF5F2}148.76 & \cellcolor[HTML]{F9E5E2}0.00 & \cellcolor[HTML]{F3F8F1}45.83 & \cellcolor[HTML]{FDFBF7}3.06 & \cellcolor[HTML]{F9E5E2}760.21 & \cellcolor[HTML]{FAEBE8}2.75 & \cellcolor[HTML]{FCF8F4}100.85 & \cellcolor[HTML]{FBF3EF}3.12 & \cellcolor[HTML]{FDFBF7}48.78 \\
MiMo & Tool & \cellcolor[HTML]{FBFBF7}6.56 & \cellcolor[HTML]{FAEDEA}366.75 & \cellcolor[HTML]{EBF5EC}22.86 & \cellcolor[HTML]{FDFBF7}105.82 & \cellcolor[HTML]{F3F8F1}17.31 & \cellcolor[HTML]{F9E8E5}242.48 & \cellcolor[HTML]{F3F8F1}10.35 & \cellcolor[HTML]{F3F8F1}65.02 & \cellcolor[HTML]{E1F1E5}\underline{55.12} & \cellcolor[HTML]{FDFBF7}51.67 & \cellcolor[HTML]{F7FAF4}9.20 & \cellcolor[HTML]{FBFBF7}303.84 & \cellcolor[HTML]{FBF1EE}6.36 & \cellcolor[HTML]{F3F8F1}86.22 & \cellcolor[HTML]{FCF5F2}5.46 & \cellcolor[HTML]{FCF5F2}70.96 \\
GLM & Prompt & \cellcolor[HTML]{F3F8F1}7.85 & \cellcolor[HTML]{F9E5E2}641.46 & \cellcolor[HTML]{FBF3EF}5.08 & \cellcolor[HTML]{FAEAE7}126.92 & \cellcolor[HTML]{F9E5E2}0.17 & \cellcolor[HTML]{F9E5E2}282.83 & \cellcolor[HTML]{FCF5F2}4.41 & \cellcolor[HTML]{FBF0EC}164.31 & \cellcolor[HTML]{FCF4F1}7.17 & \cellcolor[HTML]{FBF0EC}84.37 & \cellcolor[HTML]{FCF8F4}2.90 & \cellcolor[HTML]{FAEDEA}498.09 & \cellcolor[HTML]{FDFAF7}17.37 & \cellcolor[HTML]{F7FAF4}88.25 & \cellcolor[HTML]{F9E5E2}0.20 & \cellcolor[HTML]{F9E8E5}215.37 \\
GLM & Tool & \cellcolor[HTML]{F9E5E2}0.00 & \cellcolor[HTML]{FAEAE7}367.97 & \cellcolor[HTML]{F9E5E2}0.00 & \cellcolor[HTML]{F9E5E2}278.79 & \cellcolor[HTML]{FCF8F4}12.08 & \cellcolor[HTML]{EFF7EF}142.13 & \cellcolor[HTML]{F9E8E5}0.41 & \cellcolor[HTML]{FAEAE7}228.98 & \cellcolor[HTML]{F9E5E2}0.00 & \cellcolor[HTML]{F9E5E2}141.90 & \cellcolor[HTML]{F3F8F1}20.12 & \cellcolor[HTML]{FCF5F2}361.02 & \cellcolor[HTML]{F2F8F0}39.00 & \cellcolor[HTML]{FAEAE7}293.15 & \cellcolor[HTML]{FDFBF7}9.44 & \cellcolor[HTML]{FAEDEA}92.59 \\
Qwen & Prompt & \cellcolor[HTML]{F9E8E5}0.12 & \cellcolor[HTML]{FCF5F2}343.77 & \cellcolor[HTML]{FAEAE7}3.30 & \cellcolor[HTML]{F9E8E5}131.74 & \cellcolor[HTML]{F9E8E5}0.91 & \cellcolor[HTML]{FBF3EF}193.31 & \cellcolor[HTML]{FBF3EF}3.81 & \cellcolor[HTML]{FAEDEA}175.51 & \cellcolor[HTML]{F9E5E2}0.00 & \cellcolor[HTML]{FAEDEA}91.04 & \cellcolor[HTML]{FBF0EC}0.75 & \cellcolor[HTML]{FDFBF7}308.05 & \cellcolor[HTML]{FBFBF6}26.57 & \cellcolor[HTML]{FBF0EC}200.69 & \cellcolor[HTML]{EBF5EC}42.97 & \cellcolor[HTML]{F3F8F1}22.71 \\
Qwen & Tool & \cellcolor[HTML]{FDFBF7}4.15 & \cellcolor[HTML]{FDFBF7}292.09 & \cellcolor[HTML]{FCF5F2}5.78 & \cellcolor[HTML]{FCF5F2}112.98 & \cellcolor[HTML]{FBFBF7}13.50 & \cellcolor[HTML]{FAEDEA}211.50 & \cellcolor[HTML]{F9E5E2}0.23 & \cellcolor[HTML]{F9E8E5}294.58 & \cellcolor[HTML]{FAE9E6}0.90 & \cellcolor[HTML]{F9E8E5}120.43 & \cellcolor[HTML]{FAEDEA}0.71 & \cellcolor[HTML]{EBF5EC}247.64 & \cellcolor[HTML]{EDF6ED}41.47 & \cellcolor[HTML]{FBF3EF}118.36 & \cellcolor[HTML]{FCF8F4}8.19 & \cellcolor[HTML]{FBF0EC}91.37 \\
Gemini & Prompt & \cellcolor[HTML]{FBF0EC}1.93 & \cellcolor[HTML]{F3F8F1}269.52 & \cellcolor[HTML]{F9E8E5}1.38 & \cellcolor[HTML]{EBF5EC}69.92 & \cellcolor[HTML]{EFF7EF}22.99 & \cellcolor[HTML]{FCF8F4}180.34 & \cellcolor[HTML]{FDFBF7}6.16 & \cellcolor[HTML]{F7FAF4}90.33 & \cellcolor[HTML]{F9E5E2}0.00 & \cellcolor[HTML]{F7FAF4}46.27 & \cellcolor[HTML]{EFF7EF}24.18 & \cellcolor[HTML]{FBF3EF}387.83 & \cellcolor[HTML]{F9E5E2}0.00 & \cellcolor[HTML]{F9E8E5}317.64 & \cellcolor[HTML]{FBFBF7}21.99 & \cellcolor[HTML]{FAEAE7}100.24 \\
Gemini & Tool & \cellcolor[HTML]{FAEAE7}0.34 & \cellcolor[HTML]{FCF8F4}336.24 & \cellcolor[HTML]{FBF0EC}4.70 & \cellcolor[HTML]{FBF3EF}114.81 & \cellcolor[HTML]{FAEAE7}2.69 & \cellcolor[HTML]{FAEAE7}218.37 & \cellcolor[HTML]{FBFBF7}7.08 & \cellcolor[HTML]{F9E5E2}368.39 & \cellcolor[HTML]{F9E5E2}0.00 & \cellcolor[HTML]{FAEAE7}100.23 & \cellcolor[HTML]{FCF5F2}2.14 & \cellcolor[HTML]{FCF8F4}328.85 & \cellcolor[HTML]{F9E5E2}0.00 & \cellcolor[HTML]{EFF7EF}54.18 & \cellcolor[HTML]{F9E8E5}0.27 & \cellcolor[HTML]{F9E5E2}1089.44 \\
DeepSeek & Prompt & \cellcolor[HTML]{FBF3EF}2.24 & \cellcolor[HTML]{F9E8E5}523.72 & \cellcolor[HTML]{FCF8F4}6.34 & \cellcolor[HTML]{F3F8F1}95.99 & \cellcolor[HTML]{FBF0EC}7.92 & \cellcolor[HTML]{FBF0EC}193.94 & \cellcolor[HTML]{FBF0EC}2.89 & \cellcolor[HTML]{FDFBF7}119.39 & \cellcolor[HTML]{FDFCF8}13.72 & \cellcolor[HTML]{FCF5F2}76.05 & \cellcolor[HTML]{FBF3EF}1.78 & \cellcolor[HTML]{FAEAE7}527.35 & \cellcolor[HTML]{F6F9F3}31.07 & \cellcolor[HTML]{FCF5F2}108.05 & \cellcolor[HTML]{F7FAF4}25.01 & \cellcolor[HTML]{F7FAF4}36.49 \\
DeepSeek & Tool & \cellcolor[HTML]{FCF8F4}2.94 & \cellcolor[HTML]{FBFBF7}280.72 & \cellcolor[HTML]{FAEDEA}3.90 & \cellcolor[HTML]{FBF0EC}115.15 & \cellcolor[HTML]{F7FAF4}14.31 & \cellcolor[HTML]{F3F8F1}143.49 & \cellcolor[HTML]{FCF8F4}5.64 & \cellcolor[HTML]{FBF3EF}154.92 & \cellcolor[HTML]{FBF0ED}7.05 & \cellcolor[HTML]{FCF8F4}59.69 & \cellcolor[HTML]{F9E5E2}0.05 & \cellcolor[HTML]{EFF7EF}259.32 & \cellcolor[HTML]{F9E5E2}0.00 & \cellcolor[HTML]{FAEDEA}257.47 & \cellcolor[HTML]{E7F4E9}48.53 & \cellcolor[HTML]{FBFBF7}38.42 \\
Sol-M & Prompt & \cellcolor[HTML]{F7FAF4}7.58 & \cellcolor[HTML]{EFF7EF}219.11 & \cellcolor[HTML]{E7F4E9}27.22 & \cellcolor[HTML]{F7FAF4}102.49 & \cellcolor[HTML]{FAEDEA}7.09 & \cellcolor[HTML]{FCF5F2}183.62 & \cellcolor[HTML]{EBF5EC}20.54 & \cellcolor[HTML]{EFF7EF}62.23 & \cellcolor[HTML]{FBF0ED}7.05 & \cellcolor[HTML]{FBF3EF}80.28 & \cellcolor[HTML]{F9E8E5}0.08 & \cellcolor[HTML]{F9E8E5}578.34 & \cellcolor[HTML]{FAE8E5}0.64 & \cellcolor[HTML]{F9E5E2}401.92 & \cellcolor[HTML]{F3F8F1}30.99 & \cellcolor[HTML]{FCF8F4}59.69 \\
Sol-M & Tool & \cellcolor[HTML]{FAEDEA}1.91 & \cellcolor[HTML]{FBF3EF}365.07 & \cellcolor[HTML]{F3F8F1}15.61 & \cellcolor[HTML]{EFF7EF}80.03 & \cellcolor[HTML]{EBF5EC}30.05 & \cellcolor[HTML]{FDFBF7}172.60 & \cellcolor[HTML]{FAEDEA}2.04 & \cellcolor[HTML]{DFF1E4}\underline{26.19} & \cellcolor[HTML]{FAEDE9}5.37 & \cellcolor[HTML]{FBFBF7}50.53 & \cellcolor[HTML]{FAEAE7}0.59 & \cellcolor[HTML]{FBF0EC}398.03 & \cellcolor[HTML]{FBEEEB}3.50 & \cellcolor[HTML]{FBFBF7}91.44 & \cellcolor[HTML]{FBF0EC}2.85 & \cellcolor[HTML]{EFF7EF}14.71 \\
Sol-X & Prompt & \cellcolor[HTML]{FCF5F2}2.37 & \cellcolor[HTML]{F7FAF4}270.98 & \cellcolor[HTML]{F7FAF4}6.64 & \cellcolor[HTML]{FCF8F4}112.78 & \cellcolor[HTML]{FCF5F2}11.33 & \cellcolor[HTML]{EBF5EC}115.91 & \cellcolor[HTML]{E7F4E9}21.36 & \cellcolor[HTML]{FCF8F4}130.11 & \cellcolor[HTML]{E6F3E9}33.71 & \cellcolor[HTML]{EBF5EC}40.62 & \cellcolor[HTML]{EBF5EC}25.29 & \cellcolor[HTML]{F3F8F1}267.53 & \cellcolor[HTML]{FCF4F1}12.35 & \cellcolor[HTML]{EBF5EC}32.96 & \cellcolor[HTML]{FAEDEA}0.63 & \cellcolor[HTML]{EBF5EC}13.75 \\
Sol-X & Tool & \cellcolor[HTML]{EBF5EC}16.10 & \cellcolor[HTML]{EBF5EC}180.61 & \cellcolor[HTML]{FBFBF7}6.61 & \cellcolor[HTML]{FAEDEA}118.13 & \cellcolor[HTML]{FDFBF7}12.87 & \cellcolor[HTML]{FBFBF7}163.11 & \cellcolor[HTML]{FAEAE7}1.68 & \cellcolor[HTML]{FBFBF7}99.89 & \cellcolor[HTML]{F7FAF4}15.23 & \cellcolor[HTML]{EFF7EF}45.73 & \cellcolor[HTML]{FBFBF7}7.22 & \cellcolor[HTML]{F7FAF4}303.07 & \cellcolor[HTML]{FCF7F4}12.70 & \cellcolor[HTML]{FDFBF7}94.77 & \cellcolor[HTML]{FAEAE7}0.30 & \cellcolor[HTML]{FBF3EF}78.67 \\
Astra-M & Prompt & \cellcolor[HTML]{E3F2E6}62.64 & \cellcolor[HTML]{E3F2E6}67.21 & \cellcolor[HTML]{DBEFE1}\textbf{78.57} & \cellcolor[HTML]{DFF1E4}\underline{11.16} & \cellcolor[HTML]{E7F4E9}59.88 & \cellcolor[HTML]{DBEFE1}\textbf{43.54} & \cellcolor[HTML]{EFF7EF}18.16 & \cellcolor[HTML]{E7F4E9}33.08 & \cellcolor[HTML]{FCF8F4}12.59 & \cellcolor[HTML]{E7F4E9}40.30 & \cellcolor[HTML]{DFF1E4}\underline{77.78} & \cellcolor[HTML]{DBEFE1}\textbf{15.21} & \cellcolor[HTML]{E9F4EA}88.76 & \cellcolor[HTML]{E7F4E9}11.76 & \cellcolor[HTML]{E3F2E6}71.66 & \cellcolor[HTML]{E7F4E9}5.63 \\
Astra-M & Tool & \cellcolor[HTML]{DBEFE1}\textbf{72.09} & \cellcolor[HTML]{DBEFE1}\textbf{28.47} & \cellcolor[HTML]{DFF1E4}\underline{66.17} & \cellcolor[HTML]{E3F2E6}14.06 & \cellcolor[HTML]{DFF1E4}\underline{62.80} & \cellcolor[HTML]{E3F2E6}54.66 & \cellcolor[HTML]{DFF1E4}\underline{27.67} & \cellcolor[HTML]{E3F2E6}30.88 & \cellcolor[HTML]{ECF6EC}25.99 & \cellcolor[HTML]{E3F2E6}3.51 & \cellcolor[HTML]{E3F2E6}71.57 & \cellcolor[HTML]{E7F4E9}94.85 & \cellcolor[HTML]{E0F1E4}\underline{90.84} & \cellcolor[HTML]{DBEFE1}\textbf{6.62} & \cellcolor[HTML]{DBEFE1}\textbf{92.48} & \cellcolor[HTML]{DBEFE1}\textbf{1.80} \\
Astra-X & Prompt & \cellcolor[HTML]{DFF1E4}\underline{71.77} & \cellcolor[HTML]{DFF1E4}\underline{41.15} & \cellcolor[HTML]{EFF7EF}21.77 & \cellcolor[HTML]{DBEFE1}\textbf{6.75} & \cellcolor[HTML]{DBEFE1}\textbf{67.85} & \cellcolor[HTML]{DFF1E4}\underline{53.62} & \cellcolor[HTML]{DBEFE1}\textbf{36.43} & \cellcolor[HTML]{DBEFE1}\textbf{5.70} & \cellcolor[HTML]{F2F8F0}18.71 & \cellcolor[HTML]{DFF1E4}\underline{3.40} & \cellcolor[HTML]{DBEFE1}\textbf{80.64} & \cellcolor[HTML]{DFF1E4}\underline{16.53} & \cellcolor[HTML]{E4F2E7}90.28 & \cellcolor[HTML]{E3F2E6}10.63 & \cellcolor[HTML]{DFF1E4}\underline{83.44} & \cellcolor[HTML]{E3F2E6}3.34 \\
Astra-X & Tool & \cellcolor[HTML]{E7F4E9}53.39 & \cellcolor[HTML]{E7F4E9}129.81 & \cellcolor[HTML]{E3F2E6}60.94 & \cellcolor[HTML]{E7F4E9}60.51 & \cellcolor[HTML]{E3F2E6}61.75 & \cellcolor[HTML]{E7F4E9}75.01 & \cellcolor[HTML]{E3F2E6}25.06 & \cellcolor[HTML]{EBF5EC}50.12 & \cellcolor[HTML]{DBEFE1}\textbf{97.83} & \cellcolor[HTML]{DBEFE1}\textbf{0.87} & \cellcolor[HTML]{E7F4E9}69.05 & \cellcolor[HTML]{E3F2E6}28.21 & \cellcolor[HTML]{DBEFE1}\textbf{91.03} & \cellcolor[HTML]{DFF1E4}\underline{9.47} & \cellcolor[HTML]{EFF7EF}32.32 & \cellcolor[HTML]{DFF1E4}\underline{3.20} \\
\bottomrule
}
\sbox{\SceneWideBox}{\begin{tabular}{@{}lc*{8}{rr}@{}}\SceneWideB\end{tabular}}
\typeout{SCENEWIDE B natural=\the\wd\SceneWideBox, available=\the\linewidth}
\ifdim\wd\SceneWideBox>\linewidth
\resizebox{\linewidth}{\height}{\usebox{\SceneWideBox}}%
\else
\begin{tabular*}{\linewidth}{@{\extracolsep{\fill}}lc*{8}{rr}@{}}\SceneWideB\end{tabular*}%
\fi
\end{minipage}

\end{minipage}\end{nolinenumbers}
\par\vspace{\dbltextfloatsep}
}]
\section{Per-Scene Quantitative Results}\label{sec:supp_breakdown}
We separate the aggregate comparison by scene and surface category to expose variation across environments. Table~\ref{tab:supp_scene_breakdown} reports all 18 configurations: glass precision/recall and F1/CD, followed by the corresponding bar metrics. M/X denotes Medium/Xhigh.

\clearpage
\twocolumn[{%
\begin{nolinenumbers}\captionsetup{hypcap=false}\noindent\begin{minipage}{\textwidth}\captionsetup{type=table}\centering
\caption*{\tablename~\ref{tab:supp_scene_breakdown}. Per-scene results (continued): reflective bar surfaces. Column order, units, and rank marks follow the preceding page.}
\noindent\begin{minipage}{\textwidth}
\centering\fontsize{9}{11}\selectfont
(c) Reflective Bar Surfaces: Precision / Recall (\%) $\uparrow$\par\vspace{4pt}
\fontsize{8.5}{11.5}\selectfont\setlength{\tabcolsep}{1.25pt}\renewcommand{\arraystretch}{1.00}
\def\SceneWideC{
\toprule
Model & Mode & \multicolumn{2}{c}{Part. Hall} & \multicolumn{2}{c}{Stairwell} & \multicolumn{2}{c}{Office 1} & \multicolumn{2}{c}{Office 2} & \multicolumn{2}{c}{Laboratory} & \multicolumn{2}{c}{Exhib. Hall} & \multicolumn{2}{c}{Caf\'{e}} & \multicolumn{2}{c}{Library} \\
\cmidrule(lr){3-4}\cmidrule(lr){5-6}\cmidrule(lr){7-8}\cmidrule(lr){9-10}\cmidrule(lr){11-12}\cmidrule(lr){13-14}\cmidrule(lr){15-16}\cmidrule(lr){17-18}
MiMo & Prompt & \cellcolor[HTML]{FCF8F4}14.33 & \cellcolor[HTML]{EFF7EF}10.13 & \cellcolor[HTML]{F0F7EF}19.14 & \cellcolor[HTML]{EBF5EC}12.79 & \cellcolor[HTML]{F0F7EF}28.30 & \cellcolor[HTML]{F0F7EF}23.64 & \cellcolor[HTML]{F9FAF5}12.89 & \cellcolor[HTML]{ECF6EC}6.60 & \cellcolor[HTML]{F9E5E2}0.00 & \cellcolor[HTML]{F9E5E2}0.00 & \cellcolor[HTML]{F9E5E2}0.00 & \cellcolor[HTML]{F9E5E2}0.00 & \cellcolor[HTML]{FBF0ED}12.96 & \cellcolor[HTML]{FCF3F0}12.93 & \cellcolor[HTML]{F9E5E2}0.00 & \cellcolor[HTML]{F9E5E2}0.00 \\
MiMo & Tool & \cellcolor[HTML]{FAEAE7}1.22 & \cellcolor[HTML]{F9E8E5}0.30 & \cellcolor[HTML]{FAEEEA}2.79 & \cellcolor[HTML]{FBF0EC}1.99 & \cellcolor[HTML]{F9E5E2}0.00 & \cellcolor[HTML]{F9E5E2}0.00 & \cellcolor[HTML]{FBF0ED}4.80 & \cellcolor[HTML]{FDFCF8}3.05 & \cellcolor[HTML]{F9E5E2}0.00 & \cellcolor[HTML]{F9E5E2}0.00 & \cellcolor[HTML]{FBEFEC}0.40 & \cellcolor[HTML]{FCF4F1}1.19 & \cellcolor[HTML]{F9E5E2}0.00 & \cellcolor[HTML]{F9E5E2}0.00 & \cellcolor[HTML]{F9E5E2}0.00 & \cellcolor[HTML]{F9E5E2}0.00 \\
GLM & Prompt & \cellcolor[HTML]{EFF7EF}29.01 & \cellcolor[HTML]{F3F8F1}6.64 & \cellcolor[HTML]{ECF6EC}20.48 & \cellcolor[HTML]{F3F8F1}6.30 & \cellcolor[HTML]{FAECE9}7.02 & \cellcolor[HTML]{FAECE9}1.57 & \cellcolor[HTML]{FAEEEA}2.14 & \cellcolor[HTML]{FAEBE8}1.06 & \cellcolor[HTML]{EFF7EF}38.82 & \cellcolor[HTML]{EFF7EF}28.53 & \cellcolor[HTML]{F9E5E2}0.00 & \cellcolor[HTML]{F9E5E2}0.00 & \cellcolor[HTML]{FCF3F0}19.56 & \cellcolor[HTML]{FBF0ED}0.45 & \cellcolor[HTML]{F9E5E2}0.00 & \cellcolor[HTML]{F9E5E2}0.00 \\
GLM & Tool & \cellcolor[HTML]{EBF5EC}43.55 & \cellcolor[HTML]{E7F4E9}32.65 & \cellcolor[HTML]{FDFCF8}9.43 & \cellcolor[HTML]{FBF3EF}2.06 & \cellcolor[HTML]{FDFAF6}15.60 & \cellcolor[HTML]{FAFBF6}7.22 & \cellcolor[HTML]{F9E5E2}0.00 & \cellcolor[HTML]{F9E5E2}0.00 & \cellcolor[HTML]{F9E5E2}0.00 & \cellcolor[HTML]{F9E5E2}0.00 & \cellcolor[HTML]{F9E5E2}0.00 & \cellcolor[HTML]{F9E5E2}0.00 & \cellcolor[HTML]{FCF6F2}24.11 & \cellcolor[HTML]{FCF6F2}25.06 & \cellcolor[HTML]{F9E5E2}0.00 & \cellcolor[HTML]{F9E5E2}0.00 \\
Qwen & Prompt & \cellcolor[HTML]{F9E5E2}0.00 & \cellcolor[HTML]{F9E5E2}0.00 & \cellcolor[HTML]{F9E5E2}1.00 & \cellcolor[HTML]{F9E5E2}0.44 & \cellcolor[HTML]{F9E5E2}0.00 & \cellcolor[HTML]{F9E5E2}0.00 & \cellcolor[HTML]{F4F9F2}13.57 & \cellcolor[HTML]{F9FAF5}3.16 & \cellcolor[HTML]{FAEAE6}0.14 & \cellcolor[HTML]{FAEAE6}2.49 & \cellcolor[HTML]{F9E5E2}0.00 & \cellcolor[HTML]{F9E5E2}0.00 & \cellcolor[HTML]{FAEEEA}0.98 & \cellcolor[HTML]{FAEEEA}0.35 & \cellcolor[HTML]{F9E5E2}0.00 & \cellcolor[HTML]{F9E5E2}0.00 \\
Qwen & Tool & \cellcolor[HTML]{F9E8E5}0.68 & \cellcolor[HTML]{FAEDEA}0.45 & \cellcolor[HTML]{F9FAF5}9.52 & \cellcolor[HTML]{F7FAF4}4.27 & \cellcolor[HTML]{FAE9E5}1.13 & \cellcolor[HTML]{FAE9E5}1.04 & \cellcolor[HTML]{FAE8E5}0.08 & \cellcolor[HTML]{FAE8E5}0.09 & \cellcolor[HTML]{F9E5E2}0.00 & \cellcolor[HTML]{F9E5E2}0.00 & \cellcolor[HTML]{F9E5E2}0.00 & \cellcolor[HTML]{F9E5E2}0.00 & \cellcolor[HTML]{FDFCF8}55.61 & \cellcolor[HTML]{F9FAF5}33.73 & \cellcolor[HTML]{F9E5E2}0.00 & \cellcolor[HTML]{F9E5E2}0.00 \\
Gemini & Prompt & \cellcolor[HTML]{FBF0EC}2.45 & \cellcolor[HTML]{FBF3EF}1.94 & \cellcolor[HTML]{FCF3F0}3.07 & \cellcolor[HTML]{FAEAE7}1.82 & \cellcolor[HTML]{F5F9F3}22.01 & \cellcolor[HTML]{F5F9F3}8.61 & \cellcolor[HTML]{FAEBE8}0.84 & \cellcolor[HTML]{FAEEEA}1.56 & \cellcolor[HTML]{F9E5E2}0.00 & \cellcolor[HTML]{F9E5E2}0.00 & \cellcolor[HTML]{FDF9F6}0.99 & \cellcolor[HTML]{FDF9F6}7.63 & \cellcolor[HTML]{FCF9F5}38.87 & \cellcolor[HTML]{F4F9F2}35.00 & \cellcolor[HTML]{F9E5E2}0.00 & \cellcolor[HTML]{F9E5E2}0.00 \\
Gemini & Tool & \cellcolor[HTML]{FAEDEA}1.79 & \cellcolor[HTML]{FAEAE7}0.32 & \cellcolor[HTML]{F4F9F2}12.22 & \cellcolor[HTML]{EFF7EF}11.24 & \cellcolor[HTML]{FBF3F0}7.86 & \cellcolor[HTML]{FBF0EC}2.53 & \cellcolor[HTML]{F9E5E2}0.00 & \cellcolor[HTML]{F9E5E2}0.00 & \cellcolor[HTML]{FBEEEB}0.27 & \cellcolor[HTML]{FBEEEB}6.09 & \cellcolor[HTML]{FCF4F1}0.49 & \cellcolor[HTML]{FBEFEC}0.66 & \cellcolor[HTML]{FAEBE8}0.67 & \cellcolor[HTML]{FAEBE8}0.32 & \cellcolor[HTML]{F9E5E2}0.00 & \cellcolor[HTML]{F9E5E2}0.00 \\
DeepSeek & Prompt & \cellcolor[HTML]{FBFBF7}18.93 & \cellcolor[HTML]{FBF0EC}1.54 & \cellcolor[HTML]{FCF6F2}3.80 & \cellcolor[HTML]{FDFBF7}2.86 & \cellcolor[HTML]{FAFBF6}20.90 & \cellcolor[HTML]{FCF7F3}3.92 & \cellcolor[HTML]{F0F7EF}13.90 & \cellcolor[HTML]{FCF3F0}2.02 & \cellcolor[HTML]{FCF7F4}3.26 & \cellcolor[HTML]{F6F9F3}24.74 & \cellcolor[HTML]{F9E5E2}0.00 & \cellcolor[HTML]{F9E5E2}0.00 & \cellcolor[HTML]{E4F2E7}75.95 & \cellcolor[HTML]{ECF6EC}50.84 & \cellcolor[HTML]{FBF0ED}66.00 & \cellcolor[HTML]{FBF0ED}75.47 \\
DeepSeek & Tool & \cellcolor[HTML]{F7FAF4}19.69 & \cellcolor[HTML]{FCF8F4}4.66 & \cellcolor[HTML]{FBF0ED}2.88 & \cellcolor[HTML]{F9E8E5}1.75 & \cellcolor[HTML]{F9E5E2}0.00 & \cellcolor[HTML]{F9E5E2}0.00 & \cellcolor[HTML]{FDFCF8}12.78 & \cellcolor[HTML]{F0F7EF}5.14 & \cellcolor[HTML]{FBF3EF}1.06 & \cellcolor[HTML]{E9F4EA}38.44 & \cellcolor[HTML]{F9E5E2}0.00 & \cellcolor[HTML]{F9E5E2}0.00 & \cellcolor[HTML]{F9FAF5}68.90 & \cellcolor[HTML]{FDFCF8}30.00 & \cellcolor[HTML]{F9E5E2}0.00 & \cellcolor[HTML]{F9E5E2}0.00 \\
Sol-M & Prompt & \cellcolor[HTML]{F3F8F1}22.76 & \cellcolor[HTML]{FDFBF7}6.19 & \cellcolor[HTML]{FAEBE8}1.58 & \cellcolor[HTML]{FCF5F2}2.23 & \cellcolor[HTML]{FBF0EC}7.42 & \cellcolor[HTML]{FBF3F0}3.43 & \cellcolor[HTML]{FCF6F2}7.03 & \cellcolor[HTML]{F4F9F2}4.65 & \cellcolor[HTML]{F9E5E2}0.00 & \cellcolor[HTML]{F9E5E2}0.00 & \cellcolor[HTML]{F9E5E2}0.00 & \cellcolor[HTML]{F9E5E2}0.00 & \cellcolor[HTML]{F9E5E2}0.00 & \cellcolor[HTML]{F9E5E2}0.00 & \cellcolor[HTML]{F9E5E2}0.00 & \cellcolor[HTML]{F9E5E2}0.00 \\
Sol-M & Tool & \cellcolor[HTML]{FDFBF7}17.39 & \cellcolor[HTML]{F7FAF4}6.35 & \cellcolor[HTML]{FCF9F5}5.04 & \cellcolor[HTML]{FBFBF7}4.21 & \cellcolor[HTML]{F9E5E2}0.00 & \cellcolor[HTML]{F9E5E2}0.00 & \cellcolor[HTML]{FCF3F0}5.84 & \cellcolor[HTML]{FCF6F2}2.66 & \cellcolor[HTML]{F9E5E2}0.00 & \cellcolor[HTML]{F9E5E2}0.00 & \cellcolor[HTML]{F9E5E2}0.00 & \cellcolor[HTML]{F9E5E2}0.00 & \cellcolor[HTML]{FAE8E5}0.55 & \cellcolor[HTML]{FAE8E5}0.04 & \cellcolor[HTML]{FAEBE8}37.27 & \cellcolor[HTML]{FAEBE8}22.55 \\
Sol-X & Prompt & \cellcolor[HTML]{FCF5F2}13.63 & \cellcolor[HTML]{FCF5F2}4.14 & \cellcolor[HTML]{FAE8E5}1.21 & \cellcolor[HTML]{FAEDEA}1.90 & \cellcolor[HTML]{F9E5E2}0.00 & \cellcolor[HTML]{F9E5E2}0.00 & \cellcolor[HTML]{ECF6EC}23.98 & \cellcolor[HTML]{FCF9F5}2.89 & \cellcolor[HTML]{F9E5E2}0.00 & \cellcolor[HTML]{F9E5E2}0.00 & \cellcolor[HTML]{F9FBF5}36.72 & \cellcolor[HTML]{F9FBF5}40.52 & \cellcolor[HTML]{F0F7EF}71.01 & \cellcolor[HTML]{FCF9F5}25.08 & \cellcolor[HTML]{E4F2E7}\underline{99.52} & \cellcolor[HTML]{ECF6EC}97.95 \\
Sol-X & Tool & \cellcolor[HTML]{FBF3EF}12.54 & \cellcolor[HTML]{FBFBF7}6.24 & \cellcolor[HTML]{FCF3F0}3.07 & \cellcolor[HTML]{FCF8F4}2.55 & \cellcolor[HTML]{FCF7F3}9.66 & \cellcolor[HTML]{FDFAF6}6.52 & \cellcolor[HTML]{FCF9F5}10.89 & \cellcolor[HTML]{FBF0ED}1.72 & \cellcolor[HTML]{E2F2E6}\underline{51.81} & \cellcolor[HTML]{FBF3EF}16.95 & \cellcolor[HTML]{FAEAE7}0.10 & \cellcolor[HTML]{FAEAE7}0.05 & \cellcolor[HTML]{DFF1E4}\underline{85.55} & \cellcolor[HTML]{F0F7EF}35.94 & \cellcolor[HTML]{ECF6EC}99.49 & \cellcolor[HTML]{E4F2E7}\underline{98.14} \\
Astra-M & Prompt & \cellcolor[HTML]{E3F2E6}62.73 & \cellcolor[HTML]{E3F2E6}52.88 & \cellcolor[HTML]{DBEFE1}\textbf{59.30} & \cellcolor[HTML]{E7F4E9}55.27 & \cellcolor[HTML]{EBF5EC}49.39 & \cellcolor[HTML]{EBF5EC}43.76 & \cellcolor[HTML]{DBEFE1}\textbf{51.85} & \cellcolor[HTML]{DBEFE1}\textbf{47.83} & \cellcolor[HTML]{FDFCF8}20.23 & \cellcolor[HTML]{FDFCF8}24.58 & \cellcolor[HTML]{E3F2E6}\underline{76.66} & \cellcolor[HTML]{DBEFE1}\textbf{84.18} & \cellcolor[HTML]{F4F9F2}68.94 & \cellcolor[HTML]{DBEFE1}\textbf{87.54} & \cellcolor[HTML]{FDFCF8}98.83 & \cellcolor[HTML]{FDFCF8}97.46 \\
Astra-M & Tool & \cellcolor[HTML]{DBEFE1}\textbf{64.96} & \cellcolor[HTML]{DBEFE1}\textbf{69.19} & \cellcolor[HTML]{DFF1E4}\underline{58.38} & \cellcolor[HTML]{DBEFE1}\textbf{68.84} & \cellcolor[HTML]{E5F3E8}64.50 & \cellcolor[HTML]{DBEFE1}\textbf{64.92} & \cellcolor[HTML]{E4F2E7}38.53 & \cellcolor[HTML]{E4F2E7}37.15 & \cellcolor[HTML]{F6F9F3}26.63 & \cellcolor[HTML]{FCF7F4}24.24 & \cellcolor[HTML]{DBEFE1}\textbf{81.51} & \cellcolor[HTML]{E3F2E6}\underline{80.13} & \cellcolor[HTML]{E8F4EA}75.60 & \cellcolor[HTML]{E8F4EA}81.21 & \cellcolor[HTML]{F4F9F2}99.14 & \cellcolor[HTML]{F4F9F2}97.78 \\
Astra-X & Prompt & \cellcolor[HTML]{DFF1E4}\underline{63.40} & \cellcolor[HTML]{DFF1E4}\underline{63.36} & \cellcolor[HTML]{E4F2E7}55.28 & \cellcolor[HTML]{E3F2E6}62.31 & \cellcolor[HTML]{DBEFE1}\textbf{80.17} & \cellcolor[HTML]{E0F1E5}\underline{62.20} & \cellcolor[HTML]{DFF1E4}\underline{44.41} & \cellcolor[HTML]{DFF1E4}\underline{42.15} & \cellcolor[HTML]{E9F4EA}42.99 & \cellcolor[HTML]{E2F2E6}\underline{42.96} & \cellcolor[HTML]{F2F8F0}37.83 & \cellcolor[HTML]{F2F8F0}73.27 & \cellcolor[HTML]{ECF6EC}74.02 & \cellcolor[HTML]{DFF1E4}\underline{83.20} & \cellcolor[HTML]{FCF6F2}95.10 & \cellcolor[HTML]{FCF6F2}93.75 \\
Astra-X & Tool & \cellcolor[HTML]{E7F4E9}47.18 & \cellcolor[HTML]{EBF5EC}25.38 & \cellcolor[HTML]{E8F4EA}49.14 & \cellcolor[HTML]{DFF1E4}\underline{62.56} & \cellcolor[HTML]{E0F1E5}\underline{67.09} & \cellcolor[HTML]{E5F3E8}46.07 & \cellcolor[HTML]{E8F4EA}29.24 & \cellcolor[HTML]{E8F4EA}16.42 & \cellcolor[HTML]{DBEFE1}\textbf{97.93} & \cellcolor[HTML]{DBEFE1}\textbf{100.00} & \cellcolor[HTML]{EAF5EB}41.13 & \cellcolor[HTML]{EAF5EB}76.32 & \cellcolor[HTML]{DBEFE1}\textbf{93.39} & \cellcolor[HTML]{E4F2E7}81.77 & \cellcolor[HTML]{DBEFE1}\textbf{99.81} & \cellcolor[HTML]{DBEFE1}\textbf{98.15} \\
\bottomrule
}
\sbox{\SceneWideBox}{\begin{tabular}{@{}lc*{8}{rr}@{}}\SceneWideC\end{tabular}}
\typeout{SCENEWIDE C natural=\the\wd\SceneWideBox, available=\the\linewidth}
\ifdim\wd\SceneWideBox>\linewidth
\resizebox{\linewidth}{\height}{\usebox{\SceneWideBox}}%
\else
\begin{tabular*}{\linewidth}{@{\extracolsep{\fill}}lc*{8}{rr}@{}}\SceneWideC\end{tabular*}%
\fi
\end{minipage}\par\vspace{12pt}
\noindent\begin{minipage}{\textwidth}
\centering\fontsize{9}{11}\selectfont
(d) Reflective Bar Surfaces: F1 (\%) $\uparrow$ / CD (cm) $\downarrow$\par\vspace{4pt}
\fontsize{8.5}{11.5}\selectfont\setlength{\tabcolsep}{1.25pt}\renewcommand{\arraystretch}{1.00}
\def\SceneWideD{
\toprule
Model & Mode & \multicolumn{2}{c}{Part. Hall} & \multicolumn{2}{c}{Stairwell} & \multicolumn{2}{c}{Office 1} & \multicolumn{2}{c}{Office 2} & \multicolumn{2}{c}{Laboratory} & \multicolumn{2}{c}{Exhib. Hall} & \multicolumn{2}{c}{Caf\'{e}} & \multicolumn{2}{c}{Library} \\
\cmidrule(lr){3-4}\cmidrule(lr){5-6}\cmidrule(lr){7-8}\cmidrule(lr){9-10}\cmidrule(lr){11-12}\cmidrule(lr){13-14}\cmidrule(lr){15-16}\cmidrule(lr){17-18}
MiMo & Prompt & \cellcolor[HTML]{F0F7EF}11.87 & \cellcolor[HTML]{EFF7EF}270.49 & \cellcolor[HTML]{EBF5EC}15.33 & \cellcolor[HTML]{EFF7EF}59.16 & \cellcolor[HTML]{F0F7EF}25.76 & \cellcolor[HTML]{EBF5EC}27.23 & \cellcolor[HTML]{ECF6EC}8.73 & \cellcolor[HTML]{F3F8F1}63.63 & \cellcolor[HTML]{F9E5E2}0.00 & \cellcolor[HTML]{FBF0ED}196.33 & \cellcolor[HTML]{F9E5E2}0.00 & \cellcolor[HTML]{F3F8F1}287.80 & \cellcolor[HTML]{FCF3F0}12.95 & \cellcolor[HTML]{EBF5EC}56.39 & \cellcolor[HTML]{F9E5E2}0.00 & \cellcolor[HTML]{F9E5E2}2980.54 \\
MiMo & Tool & \cellcolor[HTML]{FAE8E5}0.48 & \cellcolor[HTML]{FCF5F2}282.27 & \cellcolor[HTML]{FBF3EF}2.32 & \cellcolor[HTML]{FCF5F2}71.34 & \cellcolor[HTML]{F9E5E2}0.00 & \cellcolor[HTML]{F9E5E2}2872.09 & \cellcolor[HTML]{FCF9F5}3.73 & \cellcolor[HTML]{F7FAF4}66.51 & \cellcolor[HTML]{F9E5E2}0.00 & \cellcolor[HTML]{F0F7EF}23.75 & \cellcolor[HTML]{FCF4F1}0.60 & \cellcolor[HTML]{E3F2E6}48.76 & \cellcolor[HTML]{F9E5E2}0.00 & \cellcolor[HTML]{FAEDEA}416.85 & \cellcolor[HTML]{F9E5E2}0.00 & \cellcolor[HTML]{F9E5E2}2980.54 \\
GLM & Prompt & \cellcolor[HTML]{F4F9F2}10.80 & \cellcolor[HTML]{F9E8E5}699.59 & \cellcolor[HTML]{F3F8F1}9.63 & \cellcolor[HTML]{F3F8F1}60.33 & \cellcolor[HTML]{FAECE9}2.56 & \cellcolor[HTML]{FAEDEA}214.59 & \cellcolor[HTML]{FAEEEA}1.42 & \cellcolor[HTML]{FDFBF7}82.30 & \cellcolor[HTML]{E9F4EA}32.89 & \cellcolor[HTML]{ECF6EC}7.79 & \cellcolor[HTML]{F9E5E2}0.00 & \cellcolor[HTML]{F9E8E5}4732.18 & \cellcolor[HTML]{FBF0ED}0.88 & \cellcolor[HTML]{F9E5E2}609.82 & \cellcolor[HTML]{F9E5E2}0.00 & \cellcolor[HTML]{F9E5E2}2980.54 \\
GLM & Tool & \cellcolor[HTML]{E8F4EA}37.32 & \cellcolor[HTML]{E7F4E9}31.08 & \cellcolor[HTML]{FDFBF7}3.38 & \cellcolor[HTML]{F9E5E2}214.47 & \cellcolor[HTML]{FAFBF6}9.87 & \cellcolor[HTML]{EFF7EF}28.71 & \cellcolor[HTML]{F9E5E2}0.00 & \cellcolor[HTML]{F9E5E2}810.17 & \cellcolor[HTML]{F9E5E2}0.00 & \cellcolor[HTML]{FAEBE8}214.88 & \cellcolor[HTML]{F9E5E2}0.00 & \cellcolor[HTML]{FBFBF7}805.81 & \cellcolor[HTML]{FCF6F2}24.57 & \cellcolor[HTML]{FBF0EC}414.42 & \cellcolor[HTML]{F9E5E2}0.00 & \cellcolor[HTML]{F9E5E2}2980.54 \\
Qwen & Prompt & \cellcolor[HTML]{F9E5E2}0.00 & \cellcolor[HTML]{FAEAE7}502.11 & \cellcolor[HTML]{F9E5E2}0.62 & \cellcolor[HTML]{FAEAE7}121.78 & \cellcolor[HTML]{F9E5E2}0.00 & \cellcolor[HTML]{FBF0EC}177.11 & \cellcolor[HTML]{FDFCF8}5.13 & \cellcolor[HTML]{FCF8F4}88.89 & \cellcolor[HTML]{FAEAE6}0.26 & \cellcolor[HTML]{FCF9F5}145.75 & \cellcolor[HTML]{F9E5E2}0.00 & \cellcolor[HTML]{F7FAF4}456.84 & \cellcolor[HTML]{FAEEEA}0.52 & \cellcolor[HTML]{FBF3EF}397.56 & \cellcolor[HTML]{F9E5E2}0.00 & \cellcolor[HTML]{F9E5E2}2980.54 \\
Qwen & Tool & \cellcolor[HTML]{FAEBE8}0.54 & \cellcolor[HTML]{FAEDEA}493.80 & \cellcolor[HTML]{F7FAF4}5.89 & \cellcolor[HTML]{FDFBF7}69.61 & \cellcolor[HTML]{FAE9E5}1.08 & \cellcolor[HTML]{FDFBF7}136.65 & \cellcolor[HTML]{FAE8E5}0.09 & \cellcolor[HTML]{FAEAE7}294.16 & \cellcolor[HTML]{F9E5E2}0.00 & \cellcolor[HTML]{FCF6F2}146.46 & \cellcolor[HTML]{F9E5E2}0.00 & \cellcolor[HTML]{FCF5F2}1226.21 & \cellcolor[HTML]{F4F9F2}41.99 & \cellcolor[HTML]{F7FAF4}102.06 & \cellcolor[HTML]{F9E5E2}0.00 & \cellcolor[HTML]{F9E5E2}2980.54 \\
Gemini & Prompt & \cellcolor[HTML]{FAEEEA}2.17 & \cellcolor[HTML]{FBF3EF}308.24 & \cellcolor[HTML]{FBF0EC}2.28 & \cellcolor[HTML]{F9E8E5}174.63 & \cellcolor[HTML]{F5F9F3}12.38 & \cellcolor[HTML]{F7FAF4}95.28 & \cellcolor[HTML]{FAEBE8}1.09 & \cellcolor[HTML]{FCF5F2}102.45 & \cellcolor[HTML]{F9E5E2}0.00 & \cellcolor[HTML]{FAEEEA}196.89 & \cellcolor[HTML]{FDF9F6}1.75 & \cellcolor[HTML]{FBF0EC}1340.49 & \cellcolor[HTML]{FCF9F5}36.84 & \cellcolor[HTML]{F3F8F1}70.38 & \cellcolor[HTML]{F9E5E2}0.00 & \cellcolor[HTML]{F9E5E2}2980.54 \\
Gemini & Tool & \cellcolor[HTML]{FAEBE8}0.54 & \cellcolor[HTML]{FBF0EC}327.06 & \cellcolor[HTML]{EFF7EF}11.71 & \cellcolor[HTML]{FCF8F4}70.24 & \cellcolor[HTML]{FBF0EC}3.83 & \cellcolor[HTML]{FCF8F4}137.11 & \cellcolor[HTML]{F9E5E2}0.00 & \cellcolor[HTML]{F9E8E5}794.43 & \cellcolor[HTML]{FBEEEB}0.51 & \cellcolor[HTML]{FDFCF8}130.48 & \cellcolor[HTML]{FBEFEC}0.56 & \cellcolor[HTML]{EFF7EF}247.31 & \cellcolor[HTML]{FAEBE8}0.44 & \cellcolor[HTML]{FBFBF7}131.71 & \cellcolor[HTML]{F9E5E2}0.00 & \cellcolor[HTML]{F9E5E2}2980.54 \\
DeepSeek & Prompt & \cellcolor[HTML]{FBF0ED}2.86 & \cellcolor[HTML]{F9E5E2}709.30 & \cellcolor[HTML]{FCF8F4}3.26 & \cellcolor[HTML]{EBF5EC}46.36 & \cellcolor[HTML]{FCF7F3}6.60 & \cellcolor[HTML]{FBFBF7}121.92 & \cellcolor[HTML]{FCF3F0}3.53 & \cellcolor[HTML]{FBF3EF}144.72 & \cellcolor[HTML]{FCF7F4}5.76 & \cellcolor[HTML]{F9FAF5}84.22 & \cellcolor[HTML]{F9E5E2}0.00 & \cellcolor[HTML]{FAEDEA}2067.34 & \cellcolor[HTML]{ECF6EC}60.91 & \cellcolor[HTML]{FDFBF7}164.86 & \cellcolor[HTML]{FBF0ED}70.42 & \cellcolor[HTML]{FBF0ED}1.74 \\
DeepSeek & Tool & \cellcolor[HTML]{FCF6F2}7.53 & \cellcolor[HTML]{FBFBF7}274.37 & \cellcolor[HTML]{FAEDEA}2.18 & \cellcolor[HTML]{F7FAF4}64.47 & \cellcolor[HTML]{F9E5E2}0.00 & \cellcolor[HTML]{FAEAE7}303.68 & \cellcolor[HTML]{F0F7EF}7.33 & \cellcolor[HTML]{FBFBF7}72.59 & \cellcolor[HTML]{FBF3EF}2.06 & \cellcolor[HTML]{FCF3F0}169.24 & \cellcolor[HTML]{F9E5E2}0.00 & \cellcolor[HTML]{FBF3EF}1277.35 & \cellcolor[HTML]{F9FAF5}41.80 & \cellcolor[HTML]{FCF8F4}166.63 & \cellcolor[HTML]{F9E5E2}0.00 & \cellcolor[HTML]{F9E5E2}2980.54 \\
Sol-M & Prompt & \cellcolor[HTML]{F9FAF5}9.73 & \cellcolor[HTML]{F3F8F1}272.42 & \cellcolor[HTML]{FAEAE7}1.85 & \cellcolor[HTML]{FBFBF7}66.97 & \cellcolor[HTML]{FBF3F0}4.69 & \cellcolor[HTML]{FBF3EF}152.22 & \cellcolor[HTML]{F4F9F2}5.60 & \cellcolor[HTML]{EBF5EC}53.08 & \cellcolor[HTML]{F9E5E2}0.00 & \cellcolor[HTML]{FAE8E5}298.45 & \cellcolor[HTML]{F9E5E2}0.00 & \cellcolor[HTML]{FAEAE7}3430.17 & \cellcolor[HTML]{F9E5E2}0.00 & \cellcolor[HTML]{F9E8E5}543.94 & \cellcolor[HTML]{F9E5E2}0.00 & \cellcolor[HTML]{F9E5E2}2980.54 \\
Sol-M & Tool & \cellcolor[HTML]{FDFCF8}9.31 & \cellcolor[HTML]{FDFBF7}274.68 & \cellcolor[HTML]{FBFBF7}4.59 & \cellcolor[HTML]{FAEDEA}98.60 & \cellcolor[HTML]{F9E5E2}0.00 & \cellcolor[HTML]{F9E8E5}418.61 & \cellcolor[HTML]{FCF6F2}3.65 & \cellcolor[HTML]{E7F4E9}29.37 & \cellcolor[HTML]{F9E5E2}0.00 & \cellcolor[HTML]{F9E5E2}3004.90 & \cellcolor[HTML]{F9E5E2}0.00 & \cellcolor[HTML]{F9E5E2}9072.16 & \cellcolor[HTML]{FAE8E5}0.07 & \cellcolor[HTML]{FAEAE7}488.58 & \cellcolor[HTML]{FAEBE8}28.10 & \cellcolor[HTML]{FAEBE8}3.86 \\
Sol-X & Prompt & \cellcolor[HTML]{FCF3F0}6.35 & \cellcolor[HTML]{FCF8F4}279.65 & \cellcolor[HTML]{F9E8E5}1.48 & \cellcolor[HTML]{FBF3EF}77.55 & \cellcolor[HTML]{F9E5E2}0.00 & \cellcolor[HTML]{FCF5F2}148.87 & \cellcolor[HTML]{F9FAF5}5.17 & \cellcolor[HTML]{FAEDEA}151.01 & \cellcolor[HTML]{F9E5E2}0.00 & \cellcolor[HTML]{F9E5E2}3004.90 & \cellcolor[HTML]{F9FBF5}38.53 & \cellcolor[HTML]{DFF1E4}\underline{39.32} & \cellcolor[HTML]{FDFCF8}37.06 & \cellcolor[HTML]{FCF5F2}221.01 & \cellcolor[HTML]{ECF6EC}98.73 & \cellcolor[HTML]{E4F2E7}\underline{0.40} \\
Sol-X & Tool & \cellcolor[HTML]{FCF9F5}8.33 & \cellcolor[HTML]{F7FAF4}274.16 & \cellcolor[HTML]{FCF5F2}2.79 & \cellcolor[HTML]{FBF0EC}78.83 & \cellcolor[HTML]{FDFAF6}7.79 & \cellcolor[HTML]{F3F8F1}67.78 & \cellcolor[HTML]{FBF0ED}2.97 & \cellcolor[HTML]{FBF0EC}150.86 & \cellcolor[HTML]{EFF7EF}25.54 & \cellcolor[HTML]{F4F9F2}46.79 & \cellcolor[HTML]{FAEAE7}0.07 & \cellcolor[HTML]{EBF5EC}77.29 & \cellcolor[HTML]{F0F7EF}50.62 & \cellcolor[HTML]{EFF7EF}62.70 & \cellcolor[HTML]{E4F2E7}\underline{98.81} & \cellcolor[HTML]{ECF6EC}0.41 \\
Astra-M & Prompt & \cellcolor[HTML]{E4F2E7}57.38 & \cellcolor[HTML]{DFF1E4}\underline{6.49} & \cellcolor[HTML]{E3F2E6}57.21 & \cellcolor[HTML]{DFF1E4}\underline{4.35} & \cellcolor[HTML]{EBF5EC}46.40 & \cellcolor[HTML]{E3F2E6}5.44 & \cellcolor[HTML]{DBEFE1}\textbf{49.76} & \cellcolor[HTML]{E3F2E6}10.67 & \cellcolor[HTML]{FDFCF8}22.19 & \cellcolor[HTML]{E8F4EA}3.91 & \cellcolor[HTML]{E3F2E6}\underline{80.25} & \cellcolor[HTML]{E7F4E9}61.21 & \cellcolor[HTML]{E8F4EA}77.13 & \cellcolor[HTML]{E7F4E9}3.61 & \cellcolor[HTML]{FDFCF8}98.14 & \cellcolor[HTML]{FDFCF8}0.54 \\
Astra-M & Tool & \cellcolor[HTML]{DBEFE1}\textbf{67.01} & \cellcolor[HTML]{DBEFE1}\textbf{5.87} & \cellcolor[HTML]{DBEFE1}\textbf{63.18} & \cellcolor[HTML]{E7F4E9}5.79 & \cellcolor[HTML]{E0F1E5}\underline{64.71} & \cellcolor[HTML]{DBEFE1}\textbf{2.08} & \cellcolor[HTML]{E4F2E7}37.83 & \cellcolor[HTML]{DFF1E4}\underline{5.68} & \cellcolor[HTML]{F6F9F3}25.38 & \cellcolor[HTML]{E4F2E7}3.04 & \cellcolor[HTML]{DBEFE1}\textbf{80.81} & \cellcolor[HTML]{DBEFE1}\textbf{1.54} & \cellcolor[HTML]{E4F2E7}78.31 & \cellcolor[HTML]{DFF1E4}\underline{2.73} & \cellcolor[HTML]{F4F9F2}98.45 & \cellcolor[HTML]{F4F9F2}0.46 \\
Astra-X & Prompt & \cellcolor[HTML]{DFF1E4}\underline{63.38} & \cellcolor[HTML]{E3F2E6}7.21 & \cellcolor[HTML]{DFF1E4}\underline{58.58} & \cellcolor[HTML]{DBEFE1}\textbf{3.47} & \cellcolor[HTML]{DBEFE1}\textbf{70.05} & \cellcolor[HTML]{E7F4E9}6.30 & \cellcolor[HTML]{DFF1E4}\underline{43.25} & \cellcolor[HTML]{DBEFE1}\textbf{5.54} & \cellcolor[HTML]{E2F2E6}\underline{42.97} & \cellcolor[HTML]{DFF1E4}\underline{2.36} & \cellcolor[HTML]{F2F8F0}49.90 & \cellcolor[HTML]{FCF8F4}1129.07 & \cellcolor[HTML]{DFF1E4}\underline{78.34} & \cellcolor[HTML]{E3F2E6}2.92 & \cellcolor[HTML]{FCF6F2}94.42 & \cellcolor[HTML]{FCF6F2}0.67 \\
Astra-X & Tool & \cellcolor[HTML]{ECF6EC}33.00 & \cellcolor[HTML]{EBF5EC}253.39 & \cellcolor[HTML]{E7F4E9}55.04 & \cellcolor[HTML]{E3F2E6}5.08 & \cellcolor[HTML]{E5F3E8}54.63 & \cellcolor[HTML]{DFF1E4}\underline{4.02} & \cellcolor[HTML]{E8F4EA}21.03 & \cellcolor[HTML]{EFF7EF}54.20 & \cellcolor[HTML]{DBEFE1}\textbf{98.96} & \cellcolor[HTML]{DBEFE1}\textbf{0.66} & \cellcolor[HTML]{EAF5EB}53.46 & \cellcolor[HTML]{FDFBF7}1031.29 & \cellcolor[HTML]{DBEFE1}\textbf{87.19} & \cellcolor[HTML]{DBEFE1}\textbf{1.09} & \cellcolor[HTML]{DBEFE1}\textbf{98.97} & \cellcolor[HTML]{DBEFE1}\textbf{0.37} \\
\bottomrule
}
\sbox{\SceneWideBox}{\begin{tabular}{@{}lc*{8}{rr}@{}}\SceneWideD\end{tabular}}
\typeout{SCENEWIDE D natural=\the\wd\SceneWideBox, available=\the\linewidth}
\ifdim\wd\SceneWideBox>\linewidth
\resizebox{\linewidth}{\height}{\usebox{\SceneWideBox}}%
\else
\begin{tabular*}{\linewidth}{@{\extracolsep{\fill}}lc*{8}{rr}@{}}\SceneWideD\end{tabular*}%
\fi
\end{minipage}
\end{minipage}\end{nolinenumbers}
\par\vspace{\dbltextfloatsep}
}]
\clearpage

\clearpage

\end{document}